\documentclass[lettersize,journal]{IEEEtran}
\usepackage{amsmath,amsfonts}

\usepackage{algorithm}
\usepackage{float}
\newfloat{algorithm}{t}{lop}
\usepackage{xcolor}
\usepackage{algpseudocode}
\usepackage{array}
\usepackage[caption=false,font=normalsize,labelfont=sf,textfont=sf]{subfig}
\usepackage{booktabs}
\usepackage{textcomp}
\usepackage{stfloats}
\usepackage{url}
\usepackage{verbatim}
\usepackage{graphicx}
\usepackage{enumitem}
\usepackage{cite}
\usepackage{tabularx} 
\usepackage{adjustbox}
\usepackage{pdflscape}
\usepackage{multicol}
\usepackage{multirow}
\usepackage{balance}
\usepackage[a-1b]{pdfx}
\usepackage[svgnames]{xcolor}

\newcommand{\1}[1]{\bf \textcolor{black}{#1}}
\newcommand{\2}[1]{\bf \textcolor{blue}{#1}}
\newcommand{\3}[1]{\bf \textcolor{magenta}{#1}}

\definecolor{richgreen}{RGB}{25, 165, 35}
\definecolor{jadegreen}{RGB}{0, 158, 115}

\makeatletter
\newcommand\fs@spaceruled{\def\@fs@cfont{\bfseries}\let\@fs@capt\floatc@ruled
  \def\@fs@pre{\vspace{0.5\baselineskip}\hrule height.8pt depth0pt \kern2pt}%
  \def\@fs@post{\kern2pt\hrule\relax}%
  \def\@fs@mid{\kern2pt\hrule\kern2pt}%
  \let\@fs@iftopcapt\iftrue}
\makeatother

\begin{document}

\title{Exploration of a New Inter-Limb Coordination Training Paradigm using Socially Assistive Aerial Robots and Humanoid Synthetic Agents}

\author{Georgia Kouvoutsakis,$^{1}$ Caio Mucchiani,$^{1}$ Pamodya Peiris,$^{1}$ Elena Kokkoni,$^{2}$ and Konstantinos Karydis$^{1}$

\thanks{$^{1}$\;Dept. of Electrical and Computer Engineering; $^{2}$\;Dept. of Bioengineering, University of California, Riverside, 900 University Ave, Riverside, CA 92521, USA. Email:{\tt\footnotesize\{gkouv001, caiocesr, ppeir002, elenak, karydis\}@ucr.edu}. 
This work was supported in part by NSF \#CMMI-2133084 and in part by NIH (P2CHD101912): Eunice Kennedy Shriver National Institute of Child Health and Human Development, National Institute of Neurological Disorders and Stroke, National Institute of Biomedical Imaging and Bioengineering, and the American Academy of Cerebral Palsy and Developmental Medicine. Any opinions, findings, and conclusions or recommendations expressed in this material are those of the authors and do not necessarily reflect the views of the funding agencies.
}}

\maketitle

\begin{abstract}
Investigating the mechanisms of human action development and providing targeted training can substantially improve motor ability.  
Infant contingency learning environments typically use tangible interactive tools that offer a single reward. 
Aerial robots, capable of dynamic three-dimensional motion, offer the potential for more dynamic, targeted rewards.
This paper presents the development and evaluation of a two-stage closed-loop contingency learning framework featuring a Humanoid Synthetic Agent (HSA) and a Socially Assistive Aerial Robot (SA$^{\textbf{2}}$R). 
For safety at this stage of testbed development, the HSA performs and adapts kicking patterns in place of an infant, while the SA$^{\textbf{2}}$R detects changes in these patterns and offers targeted rewards in real time. 
Key testbed evaluation metrics included motion pattern recognition and classification accuracy, along with the accuracy and latency of the SA$^{\textbf{2}}$R responses. 
The research first demonstrates the advantages and limitations of a heuristic moving-window-based approach to detect various kicking patterns and studies the SA$^{\textbf{2}}$R response latency in providing a reward selected for the detected kicking pattern. 
To address the observed accuracy losses when more complex kicking patterns occur, the paper also presents an alternative pattern detection framework based on analytical digital signal processing. 
This method leverages the physical properties of the analytic signal, utilizing Hilbert-based phase extraction and a continuous relative phase to classify the recorded signals sample by sample in offline analysis. 
Shifting from discrete sign-count logic to an analytic coordination space is shown to improve classification accuracy. 
To assess the generalization capacity of these methods, the paper also considers a learning-based approach and tests against data that include synthetic noise. 
Both proposed analytical methods degrade gracefully as the degree of synthetic noise increases. 
Finally, we apply a synthetic contingency learning paradigm to the HSA, validating both real-time perception and adaptive motor behavior. 
Overall, the current work serves as the necessary technical and ethical proof-of-concept, providing a controlled environment to evaluate the technical feasibility and repeatability of the closed-loop contingency learning framework before deployment with a vulnerable population, and provides a robust foundation for responsive, real-time human-robot interaction in developmental systems studies.
\end{abstract}


\section{Introduction}
Understanding the development of human action and applying action-specific training during the early stages of neural development can advance both motor and cognitive outcomes in humans~\cite{herskind2015early, morgan2016single,novak2017early}.
In instances where actions elicit outcomes in the environment, learning the connection between the two can lead to increased action repetition~\cite{morris2022neural}. 
The process of realizing the association between an action and the resulting outcome is known as contingency learning~\cite{dickinson1984judgement}.
Prior research supports that humans are capable of detecting contingencies and accordingly adjusting their actions as early as the first year of life (i.e. in infancy)~\cite{jacquey2020detection}.
Environments that focus on infant contingency learning usually involve tangible interactive equipment designed to provide a single reward~\cite{inamdar2022effect, sen2021making}.

To overcome the limitations of the design of traditional infant contingency learning paradigms, researchers have turned to robots to deliver highly dynamic and engaging rewards.
Robots can reliably repeat a variety of activities across multiple sessions and/or personalize rewards for each human agent as needed.
For example, ground robots (e.g., humanoid, wheeled, and rolling) can perform imitation and locomotor activities to encourage general mobility in infants in open-area play-based scenarios~\cite{kokkoni2020gearing,kouvoutsakis2022feasibility, kouvoutsakis2024}.
Furthermore, ride-on robots have served both as an engaging agent providing motion stimulus and as a facilitator for infants to move from one point to another in the environment~\cite{galloway2008babies,larin2012development, vinoo2021design}. 
Those works have targeted a range of motor actions in the infants. 
However, a certain action of interest that develops early in human life and merits focused investigation is spontaneous kicking. 
Assessing the development of coordinated kicking patterns can provide insight into the motor control processes involved in more complex actions later in life, such as walking~\cite{d2003combinations}.

A well-known research tool that demonstrates associative learning across the stages of kicking development is the mobile paradigm~\cite{rovee1978topographical}.
In this paradigm, tethering an infant’s limb to an overhead mobile toy can lead to an increase in the frequency and amplitude of kicking actions as a result of the motion reward provided by the mobile.
More recent implementations have enhanced the classic paradigm through the integration of technology, providing tangible rewards. 
For instance, an overhead sensor-activated mobile has been employed, wherein the mobile remained active as long as the infant's foot remained above a designated virtual threshold~\cite{sargent2014infant, sargent2018infant}. 
Researchers have also explored whether a humanoid robot's kicking actions can motivate infants to move their legs through imitation of the robot's behavior~\cite{fitter2019socially, deng2021using, pulido2019adaptation}. 
In the latter paradigms, most infants learned to respond to the robot's contingent rewards by moving their legs more during reward phases and/or displaying behaviors suggestive of imitation. 
Given these promising results and the limited research on the use of robots in contingency learning paradigms, further studies are needed to determine the effectiveness of these novel tools as alternatives to traditional apparatuses. 

A compelling platform for delivering targeted rewards involves aerial robots (specifically rotary-wing with multiple rotors, like a quadrotor).
Unlike tethered mobiles that remain confined to a fixed overhead plane, a quadrotor can provide contingent rewards by moving in three-dimensional space and executing motion with various amplitudes and velocities~\cite{karydis2017energetics}.
This mobility allows for tailoring the reward stimulus to an infant's motor capabilities, such as dynamically adjusting proximity, direction, and motion intensity to reinforce specific kicking patterns and sustain engagement beyond what static or single-plane apparatuses can achieve. 
However, compared to other types of robots, maintaining stable operation can be complex, especially considering the anticipated rapid switching between motion actions (i.e. pure rotation, translation, and general 3D rigid body motion) about/along different directions. 
Consequently, aerial robots often require more advanced sensors and additional peripheral equipment, along with more sophisticated controllers. 
Earlier work explored whether aerial robots and the associated standard-of-practice linear and nonlinear motion controllers can be used to achieve efficient and highly responsive tracking of two-dimensional infant kicking trajectories~\cite{kouvoutsakis2022using}.
The findings of that work support the capacity of aerial robots to match infant leg motion during a reward. 
However, employing various coordination patterns to produce such motion and elicit a reward has yet to be explored.
\looseness=-1

In this work, we present a two-stage closed-loop contingency learning framework that utilizes a Socially Assistive Aerial Robot (SA$^{\textbf{2}}$R) to detect lower inter-limb coordination in a Humanoid Synthetic Agent (HSA) and deliver real-time targeted 3D rewards that dynamically guide the HSA's kicking pattern selection. 
An HSA was employed at this stage of testbed development to generate kicking motion while lying in a supine position. 
Kinematic data were provided via on-body sensors, and a coordination pattern detection and classification algorithm informed when the SA$^{\textbf{2}}$R should provide a reward in the form of distinctive motion patterns in 3D space. 
Key indicators for assessing testbed feasibility included coordination pattern detection and classification accuracy, as well as the resulting SA$^{\textbf{2}}$R response accuracy and latency. 
The initial testbed feasibility, specifically regarding real-time robot hardware responses, was validated using a heuristic moving-window detection logic. 
However, while this baseline method successfully triggered rewards, it exhibited limitations in classifying complex patterns because of its reliance on static thresholds and a fixed-length buffer. 
To overcome these bottlenecks and improve classification fidelity, we developed an alternative analytical Digital Signal Processing (DSP) framework. 
This approach utilizes Hilbert-based phase extraction and Continuous Relative Phase (CRP) to classify the recorded signals sample by sample in offline analysis, with higher temporal resolution.  
\looseness=-1

In addition to the analytical methods, we also tested against a data-driven approach using Long Short-Term Memory (LSTM) networks, to inherently learn temporal dependencies and non-linear patterns directly from raw sensor data. 
Finally, we performed a comprehensive tripartite evaluation, comparing heuristic, analytical, and learning-based architectures, to characterize the trade-offs between computational robustness, temporal precision, and generalization under different degrees of synthetic noise added to the data.

In all, this work contributes:
\begin{itemize}
    \item A comparative evaluation of heuristic (moving-window), analytical (the proposed DSP pipeline), and learning-based (LSTM) motion detection strategies in terms of classification accuracy, detection latency, and robustness to synthetic noise. 
    \item A computational framework to link kicking motion to aerial robot motion commands in real time. 
    \item A closed-loop synthetic contingency learning paradigm wherein the HSA dynamically adapts its kicking pattern selection via a Softmax Q-learning controller driven by real-time SA$^{\textbf{2}}$R targeted 3D rewards. 
    \item A paradigm where synthetic agents may be utilized to expedite testbed development of motor training environments while reducing risks for young children. 
\end{itemize}
This research serves as the necessary technical and ethical proof-of-concept for exploring developmental processes in both human and artificial systems, by providing a controlled environment to evaluate the technical feasibility and repeatability of the closed-loop contingency learning framework before deployment with a vulnerable population. 

\begin{figure}[!t] 
\vspace{3pt}
\centering
\includegraphics[trim={0cm, 0.40cm, 0cm, 0cm}, clip, width=0.9\columnwidth]{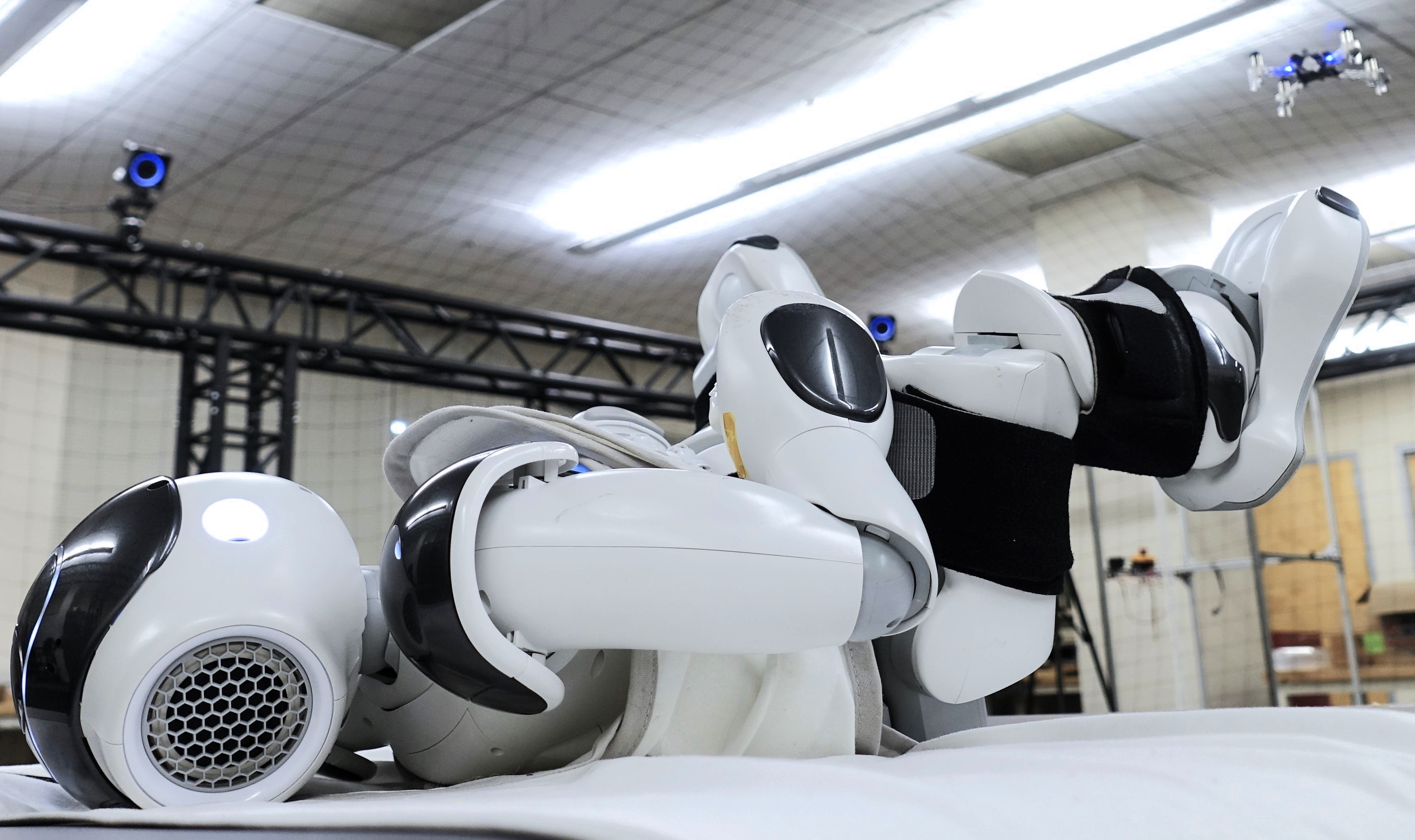} 
\vspace{-6pt}
\caption{
Snapshot from real-time interaction of the HSA and SA$^{\textbf{2}}$R (depicted at the top right part of the image). 
The HSA performs infant-like kicking motions, and in response, the SA$^{\textbf{2}}$R dynamically adjusts its position when HSA inter-limb coordination is detected. } 
\label{fig:figure_system}
\vspace{-12pt}
\end{figure}

The remainder of the paper is organized as follows.
Section~\ref{sec:materialsAndMethods} outlines the overall experimental setup, presents the heuristic, analytical DSP, and LSTM classification architectures, and details the Softmax Q-learning adaptive controller and trial protocol. 
Section~\ref{sec:results} highlights the main results, including a cross-comparison of all three detection and pattern classification methodologies, the findings from deploying the moving-window-based algorithm to determine control actions for the SA$^{\textbf{2}}$R, and the experimental validation of closed-loop contingency learning and action adaptation.  
Section~\ref{sec:discussion} discusses the key findings and current limitations, and Section~\ref{sec:conclusion} concludes the paper.
\looseness=-1

\begin{figure*}[!t]
  \vspace{6pt}
  \includegraphics[trim={0cm, 0cm, 1cm, 0cm},clip,width=0.9\linewidth]{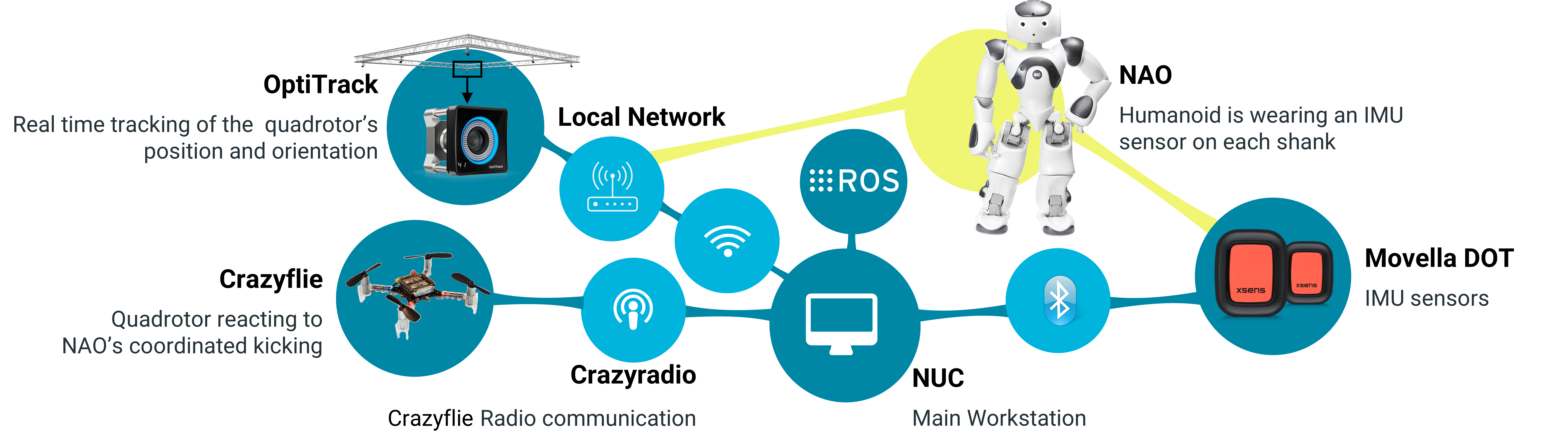} 
  \vspace{-3pt}
  \caption{Our communication framework enabled real-time interaction between the HSA and the SA$^{\textbf{2}}$R. 
  The HSA operated independently of the rest of the system, with IMU sensors collecting leg motion data. 
  Collected IMU data were sent to and processed in the main workstation (NUC).
  An OptiTrack motion capture camera system provided the 3D pose information of the SA$^{\textbf{2}}$R. 
  All components communicated via ROS across a local network in the NUC.}
  \label{fig:figure_process}
  \vspace{-12pt}
\end{figure*}

\section{Materials and Methods}\label{sec:materialsAndMethods}

The goal of this work is dual: to detect coordinated kicking motions of an HSA and then to control a SA$^{\textbf{2}}$R flying above the HSA (Fig.~\ref{fig:figure_system}) such that it responds to the coordinated kicking of the HSA by moving autonomously in 3D space; the motion is in different directions depending on the coordination pattern detected in the HSA kicking. 
We outline the physical setup and experimental protocol, including the distinct kicking coordination patterns considered in this work and the two methodologies for kicking pattern detection and classification.

\subsection{Physical Setup}
The overall testbed is shown in Fig.~\ref{fig:figure_process}. 
It includes an HSA (NAO, Aldebaran Robotics) and an SA$^{\textbf{2}}$R (Crazyflie 2.1 quadrotor, BitCraze). 
The HSA was placed in a supine position on a flat horizontal surface and was secured with soft straps. 
The straps were used to reduce the substantial rolling motion of the torso of the HSA that would make the latter slide and eventually fall off the table.\footnote{~An alternative approach (inspired empirically by how infants behave in similar settings) would be to also control the arms of the HSA to reduce momentum from kicking (e.g., by extending them horizontally and in parallel to the surface) or even counter-balancing it by actively moving the arms in response to specific kicking patterns. However, doing so would add unnecessary complexity to the overall setup without offering any advantages to the goal of this study, and is thus left as part of future investigations.} 
Two wireless inertial measurement unit (IMU) sensors (Movella DOT [formerly Xsens]) were attached to the  shank of both legs of the HSA. 
The IMU sensors provide real-time kinematic data from HSA kicking. 
The angular velocity data collected from the IMU sensors were used to detect inter-limb coordination. 
An 8-camera motion capture system (Optitrack Prime X22) was used to provide real-time pose (i.e. position and orientation) measurements for the SA$^{\textbf{2}}$R. 
Collected pose data were then used to control the SA$^{\textbf{2}}$R motion when providing the desired rewards. 
An Intel NUC mini PC was used to process the data, perform computations, and enable communication among the different hardware components of the testbed. 
It receives data from the IMU sensors via Bluetooth, utilizes Crazyradio (2.4 GHz USB radio) to communicate with the SA$^{\textbf{2}}$R and issue commands, and connects to the motion capture system over a local network using Wi-Fi. 
To facilitate the extension and reuse of this work, we aimed to integrate open-source tools to the extent possible. 
To enable efficient real-time message-passing and service requests between the different processes, the testbed employed the open-source Robot Operating System (ROS).\footnote{~\url{https://www.ros.org/}}
The open-source Movella DOT PC SDK\;\footnote{~\url{https://base.movella.com/s/article/Movella-DOT-PC-SDK-Guide}} was used to facilitate the interface and retrieval of kinematic data from the IMUs. 
Control of the joints of the HSA was accomplished using the OEM open-source SDK.\footnote{~\url{http://doc.aldebaran.com/1-14/dev/python/index.html}}
The SA$^{\textbf{2}}$R used the OEM firmware for low-level control (regulation of rotor angular velocities), whereas an open-source interfacing software~\cite{preiss2017crazyswarm} enabled the transmission of high-level commands. 
The default, standard-of-practice nonlinear controller~\cite{mellinger2011minimum} was used for the SA$^{\textbf{2}}$R trajectory tracking. 

The testbed targets infants aged $3–-6$ months, a range chosen for its consistency with classic mobile paradigm studies. 
At this developmental stage, infants typically possess the ability to focus on and track objects at distances up to $1.5$\;m~\cite{braddick1979photorefractive}. 
While early mobile paradigms utilized stimuli positioned approximately $0.3$\;m above the abdomen~\cite{rovee1969conjugate}, our testbed was informed by robotic toy studies using heights of roughly $0.5$\;m~\cite{emeli2021motivating}. 
To ensure both perceptual relevance and physical safety, we implemented the following technical parameters. (1) \emph{Safety Offset}: The SA$^{\textbf{2}}$R maintained an offset of approximately $0.3$\;m away from the HSA's feet to prevent impact in the event of a technical fault or stall. (2) \emph{Dynamic Altitude and Horizontal Distance Range}: The SA$^{\textbf{2}}$R was set to operate at a height of $0.6$\;m ($\pm0.1$\;m during vertical rewards) above the horizontal surface the HSA is lying upon, with the latter’s ‘eyes’ at a height of approximately $0.12$\;m. 
The horizontal rewards were designed to remain within a $\pm0.1$\;m range as well. 
The testbed is configurable, allowing stimulus distances to be tailored to individual infant proportions and capabilities~\cite{chen2002making}.
\looseness=-1

\subsection{Experimental Protocol}

The kicking motion of the HSA was defined as a cyclical pattern of extension followed by flexion, similar to infant kicking~\cite{geerdink1996organization}. 
For the HSA, hip flexion and extension were achieved by manipulating its hip pitch angle, whereas knee flexion and extension were achieved by adjusting the knee pitch angle of the HSA. 
For the joint hip and knee flexion-extension, both the hip pitch and knee pitch were adjusted. 
For a simple unilateral kick, including hip flexion-extension, the hip pitch transitioned from an initial position of $-1.0$\;rad to a final position of $0.3$\;rad. 
For a kick that includes both hip and knee flexion-extension, the hip pitch ranged in the interval of $[-0.5, 0.2]$\;rad, and the knee pitch ranged within the $[0.2, 1.0]$\;rad interval. 

\begin{figure*}[!t]
  \centering
  \includegraphics[width=0.95\linewidth, trim={2.55cm 3.5cm 12.25cm 0cm}, clip]{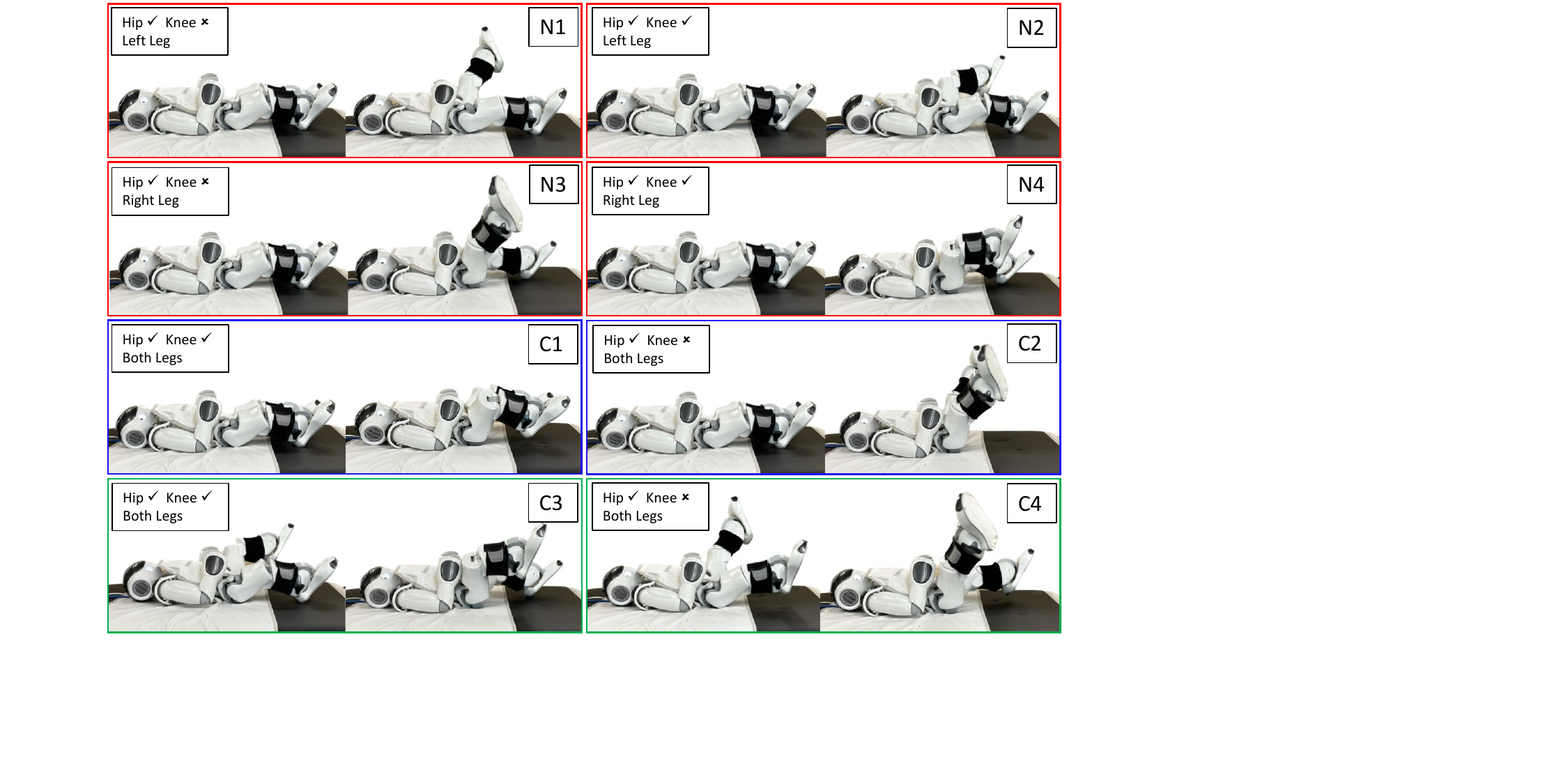} 
  \vspace{-12pt}
  \caption{The eight HSA kicking patterns that were considered in this work. Patterns N1 through N4 demonstrate unilateral kicking with either limb, including flexion-extension of the hip or both the hip and knee joints, without any inter-limb coordination. 
  Patterns C1 and C2 demonstrate in-phase inter-limb coordination, a synchronized flexion-extension of joints in opposing limbs. 
  Conversely, patterns C3 and C4 exhibit anti-phase inter-limb coordination, an alternating flexion-extension of joints in opposing limbs. 
  Checked joints denote active joints for each pattern.}
  \label{fig:nao_kicking}
  \vspace{-14pt}
\end{figure*}

The HSA executed pre-programmed kicking sequences that were comprised of eight unique kicking patterns, which are depicted in panels N1--N4 and C1--C4 in Fig.~\ref{fig:nao_kicking}. 
The kicking patterns varied from simple unilateral kicking motion to more complex inter-limb coordinated motion, such as in-phase or anti-phase coordination between the hip and knee of opposite legs. 
These patterns were selected to emulate the kicking motions observed in infants \cite{thelen1983shifting}.
Kicking patterns within a single sequence occurred only once. 
The order in which they were arranged was randomized by selection without replacement. 
The order was randomized to create diverse kicking sequences for testing our method. 
The total duration of each kicking sequence was $180$\;s. 
To ensure the total duration for all potential sequences of kicking patterns, we balanced the execution time for each pattern to $20$\;s for cases N1--N4 and $25$\;s for cases C1--C4. 
Because different patterns engaged different HSA leg motors, the number of full cycles required to perform completed motions within the allocated execution time varied among the various patterns. 
Table~\ref{tab:kicking_pattern} provides the specific information. 
A total of 40 kicking sequences were generated and performed using the HSA. 
Of these, 10 were used in a preliminary testing phase to determine the key algorithm parameters (as described next). 
The remaining 30 kicking sequences were used for algorithm testing and evaluation purposes.

\renewcommand{\arraystretch}{1.15}
\begin{table}[!t]
\centering
\caption{HSA Kicking Patterns and Desired SA$^{\textbf{2}}$R Response.}
\vspace{-4pt}
\label{tab:kicking_pattern}
\begin{tabular}{@{}>{\raggedright}p{0.2cm} >{\raggedright}p{2.39cm} >{\centering}p{1.20cm} >{\centering}p{0.87cm} >{\centering}p{0.60cm} >{\centering\arraybackslash}p{1.50cm}@{}}
\toprule
\multirow{2}{*}{ID} & HSA & ILC & Duration & $\#$ & SA$^{\textbf{2}}$R \\
 & Pattern & Type & (s) & Cycles & Action \\
\midrule
N1 & Left Hip & \multirow{4}{*}{No} & \multirow{4}{*}{20} & \multirow{4}{*}{10} & \multirow{4}{*}{Hover} \\
N2 & Left Hip-Knee &  &  &  &  \\
N3 & Right Hip & &  &  &  \\
N4 & Right Hip-Knee & &  & & \\
\midrule
C1 & Left-Right Hip-Knee & ~\multirow{2}{*}{In-Phase} & \multirow{2}{*}{25} & 17 & \multirow{1.25}{*}{Move} \\
C2 & Left-Right Hip & & & 13 & \multirow{0.75}{*}{Vertically} \\
\midrule
C3 & Left-Right Hip-Knee & \multirow{2}{*}{Anti-Phase} & \multirow{2}{*}{25} & 14 & \multirow{1.25}{*}{Move} \\
C4 & Left-Right Hip & & & 13 & \multirow{0.75}{*}{Horizontally}  \\
\bottomrule
\end{tabular}
\vspace{-18pt}
\end{table}

Three different SA$^{\textbf{2}}$R actions provided in response to HSA kicking motions were considered (Table~\ref{tab:kicking_pattern}). 
An action of moving vertically along the SA$^{\textbf{2}}$R body-fixed z-axis pointing toward the ground (not shown in the figure) was given in the cases of In-Phase inter-limb coordination (ILC). 
Similarly, lateral motion (parallel to the ground along the body-fixed y-axis pointing toward the right side of the SA$^{\textbf{2}}$R) occurred when in Anti-Phase ILC. 
For no ILC cases (i.e. when there was either no kicking at all or no coordinated kicking), the SA$^{\textbf{2}}$R remained stationary in mid-air (i.e. hover).  
All three actions were chosen to last for $1.2$\;s. Such timing has been found to be effective for infant contingency learning with robots~\cite{fitter2019socially}. 

\subsection{Classification of Inter-limb Coordination Patterns}~\label{sec:TimeWindowDetectionAndControl}
\begin{figure}[!t]
\centering
\includegraphics[width=0.65\columnwidth,trim={8cm 0.8cm 12cm 7cm},clip]{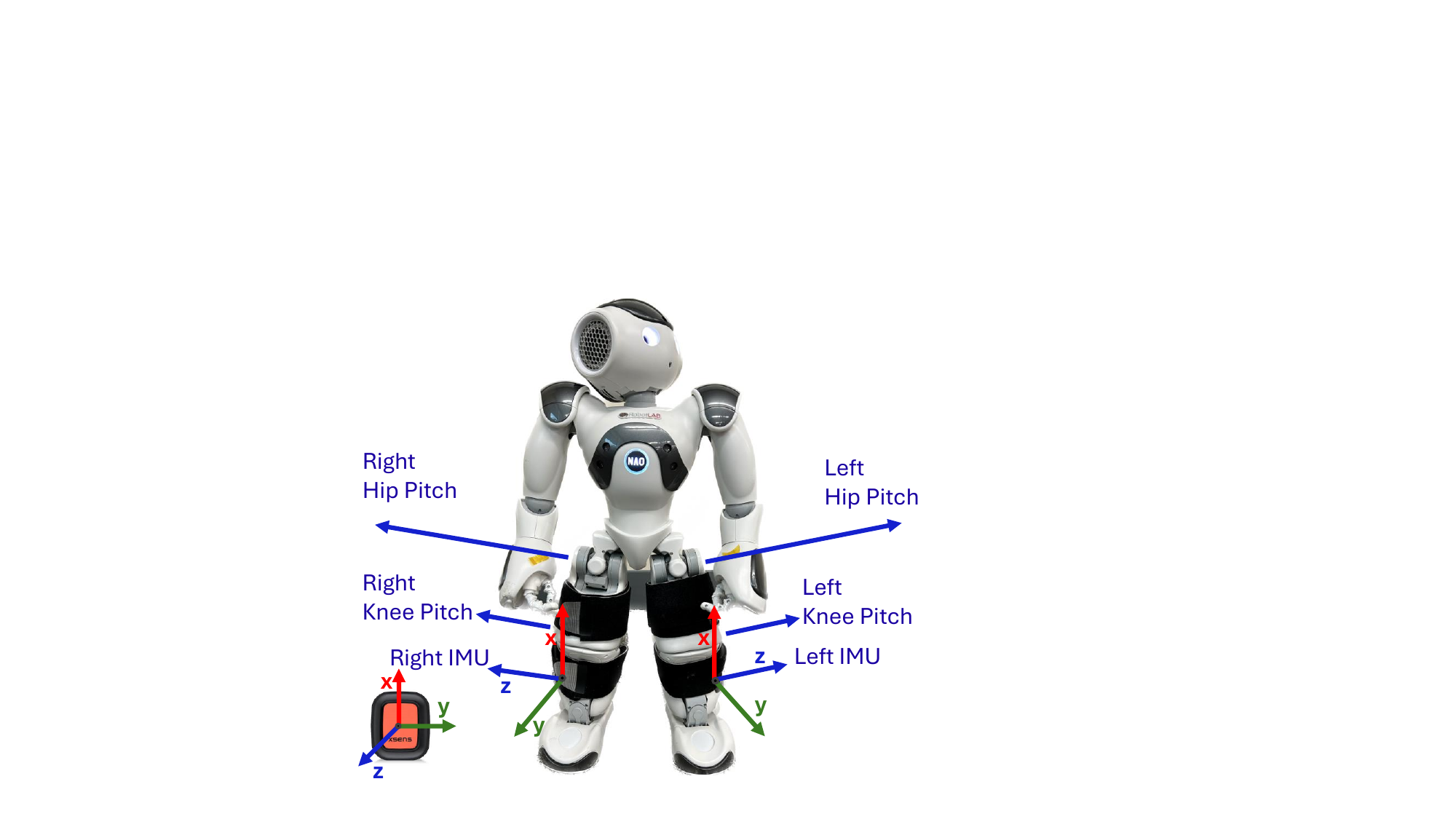}
\vspace{-6pt}
  \caption{Axes of rotation for HSA hip and knee flexion and extension. The two IMUs attached to the HSA's shanks are highlighted.}
  \label{fig:nao_joints}
  \vspace{-15pt}
\end{figure}

Angular velocity data from the IMUs along the sensors' z-axes (Fig.~\ref{fig:nao_joints}) were processed in real time to detect the presence and classify the type of ILC in HSA kicking. 
We considered two methodologies to detect and classify kicking patterns. 
The first is a heuristic method based on reading data via a moving time window and comparing the instantaneous changes in angular velocity between the two legs. 
The second method is based on analytical digital signal processing (DSP) to leverage the properties of the analytic angular velocity signals and classify the recorded signals sample by sample in offline analysis. 
To evaluate the proposed classification methods, we also implemented and tested against a learning-based method (i.e. an LSTM network). 
Finally, we performed a tripartite comparison using evaluation data affected by different degrees of synthetic noise. 
The input signals were corrupted with band-limited Gaussian noise ($0.4-1.0$\;Hz) at incremental angular velocity amplitudes from $5$\;deg/s to $20$\;deg/s.

Once a classification was made, a signal was sent to the SA$^{\textbf{2}}$R to perform the corresponding action. 
The actions were re-determined every $1.2$\;s as per Table~\ref{tab:kicking_pattern} in response to perceived changes in the HSA kicking pattern until a full sequence was completed. 
Next, we present the three developed kicking pattern detection and classification algorithms. 

\subsubsection{Moving-window-based Pattern Classification}
Algorithm~\ref{alg:alg1} describes how to enable joint moving-window-based ILC pattern detection and classification. 
The algorithm begins by initializing two data buffers $B_L$ and $B_R$ to store time-stamped angular velocity data for the left ($\omega_L$) and right ($\omega_R$) legs, respectively. 
As new data are received in real time, a moving time window lasting for $\delta$ s is used to keep the most recent measurements in those buffers. 
Let $K$ be the length of the discretized moving time window computed as $K=\delta f$, where $f$ is the data-logging frequency. 
Threshold $\delta$ is a hyperparameter of this method. 
A shorter moving window (i.e. lower $\delta$ values) has two potential shortcomings. 
First, it can lead to chattering-like behaviors, where the classification of the detected HSA kicking pattern may change abruptly. 
Second, it also entails the risk that the captured data will not be sufficient to perform classification at all. 
In contrast, a longer moving window does not suffer from the above shortcomings but may lead to a delayed reaction from the SA$^{\textbf{2}}$R and risk providing an inappropriate reward. 

The received data undergo two types of filtering. 
First, the angular velocity data at time $t$ are read, and those below a cutoff angular velocity threshold, $\epsilon>0$, are attenuated. 
Since single-leg kicks by definition belong to the no ILC category, if either leg's angular velocity is below the threshold $\epsilon$, then both angular velocities are filtered to a zero value, that is
\begin{equation}\label{eq:threshold}
\begin{aligned}
\omega'_j(t) =
\begin{cases}
0, & |\omega_j(t)| < \epsilon \\
\omega_j(t), & \text{otherwise}
\end{cases}
\qquad j \in \{L, R\}
\end{aligned}
\end{equation}

Threshold $\epsilon$ is another hyperparameter of this method. 
Applying it helps reduce false-positive detection that would be caused by measurement noise and small bouts of motion that would not be part of any HSA kicking pattern, as listed in Table~\ref{tab:kicking_pattern}. 
Specifically, an increase in $\epsilon$ would lead to a loss of information when both the hip and knee are moving, as such joint motion exhibits a reduced leg range of motion. 
In contrast, a decrease in $\epsilon$ allows more noise in the signal, which could contribute to misclassification. 

The interim filtered signals then underwent Gaussian filtering for more subtle noise reduction and smoothing. 
We get 
\begin{equation}
\begin{aligned}
\bar{\omega}_L(t_k) &= \frac{1}{\sqrt{2\pi}\sigma} \sum_{m=-r}^{r} \omega'_L(t_{k+m}) e^{-\frac{m^2}{2\sigma^2}}\;,  \\
\bar{\omega}_R(t_k) &= \frac{1}{\sqrt{2\pi}\sigma} \sum_{m=-r}^{r} \omega'_R(t_{k+m}) e^{-\frac{m^2}{2\sigma^2} }\;,
\end{aligned}
\label{eq:Gaussian}
\end{equation}
where $r$ is the radius of the Gaussian kernel determined for a specific standard deviation value $\sigma$, a hyperparameter of our method, and $t_k \in \{1,\ldots,K\}$. 
Whenever $\bar{\omega}_L(t_k) = 0$ or $\bar{\omega}_R(t_k) = 0$, both are set to zero, so that a classification requires activity in both legs. 
Let the instantaneous changes in filtered angular velocities be
\begin{equation}
\begin{aligned}
    \Delta \omega_{L}(t_{k}) &= \bar{\omega}_{L}(t_{k}) - \bar{\omega}_{L}(t_{k-1})\;,\\
    \Delta \omega_{R}(t_{k}) &= \bar{\omega}_{R}(t_{k}) - \bar{\omega}_{R}(t_{k-1})\;.
\end{aligned}
    \label{eq:DeltaOmega}
\end{equation}
To detect the presence of coordination in kicking data and classify its type, we first define a decision function $C(t_k):\{\Delta \omega_{L}(t_k),\Delta \omega_{R}(t_k)\}\rightarrow\{-1,0,1\}$, where 
\begin{equation}\label{eq:inst_C}
    C(t_k) = 
\begin{cases} 
    -1, & 
    \begin{aligned}
        & \text{if } (\Delta \omega_{L}(t_k) > 0 \text{ and } \Delta \omega_{R}(t_k) < 0) \\
        & \text{or } (\Delta \omega_{L}(t_k) < 0 \text{ and } \Delta \omega_{R}(t_k) > 0)
    \end{aligned} \vspace{6pt} \\
    \vspace{6pt}
    0, & \text{if } \Delta \omega_{L}(t_k) = 0 \text{ and } \Delta \omega_{R}(t_k) = 0 \\
    1, & 
    \begin{aligned}
        & \text{if } (\Delta \omega_{L}(t_k) > 0 \text{ and } \Delta \omega_{R}(t_k) > 0) \\
        & \text{or } (\Delta \omega_{L}(t_k) < 0 \text{ and } \Delta \omega_{R}(t_k) < 0)
    \end{aligned}
\end{cases}.
\end{equation}

The decision function $C(t_k)$ operates in the space of instantaneous changes in the filtered angular velocities. 
To prevent chattering in detection and classification, we apply~\eqref{eq:inst_C} to all values contained within a given moving time window, that is, $t_k\in1,\ldots,K$, yielding vector $C_t$. 
Let $N_i$ with $i=\{-1,0,1\}$ denote the number of occurrences of values $-1$, $0$, and $1$ in $C_t$, respectively, and compute ratios $P_i=N_i/K$. 
Define also the dominant pattern threshold, $P$. 
Threshold $P$ is expressed as a percentage of the moving time window and is a hyperparameter of our method that affects the number of the same instantaneous classifications within a specific time window needed to classify the action contained within this time window with label $C=\{\text{Anti-Phase,  No, In-Phase}\}$ ILC for $i=\{-1,0,1\}$, respectively. 
If $P_i \ge P$ for any $i=\{-1,0,1\}$, the time window is classified as the corresponding ILC. 
If the condition is not met for any of the three cases, then the classification defaults to `No ILC.'

\floatstyle{spaceruled}
\restylefloat{algorithm}
\setlength{\intextsep}{5pt} 
\setlength{\textfloatsep}{5pt} 
\begin{algorithm}[!t]
\begin{small}
\caption{Real-time Detection and Classification of Coordination Patterns in Kicking Motion} 
\label{alg:alg1}
\begin{algorithmic}[1] 
\Require Angular velocities $\omega_L(t)$ and $\omega_R(t)$ 
at time instant $t$.
\Ensure Label: $C \in \{\text{Anti-Phase, No, In-Phase}\}~\text{ILC}$ 

\State \textbf{Initialization:}
\begin{itemize}
    \item Set thresholds $\delta$ and $P$, and filter cutoffs $\epsilon$ and $\sigma$.
    \item Initialize data buffers $B_L$,  $B_R$, and $C_t$. 
\end{itemize}

\State \textbf{Data Collection:} For each new angular velocity reading $\omega(t)$: 
\begin{itemize}
    \item Store $(t, \omega(t))$ in the corresponding buffer, $B_L$ or $B_R$.
    \item Apply moving time window, $\delta$, to $B_L$ and $B_R$. 
\end{itemize} 
 
\State \textbf{Data Filtering:}
\begin{itemize}
    \item Apply threshold $\epsilon$ to each leg as per~\eqref{eq:threshold}. 
    \item Apply Gaussian filtering~\eqref{eq:Gaussian} to thresholded values.
    \item Set $\bar{\omega}_L(t)$ and $\bar{\omega}_R(t)$ to zero wherever either is zero.
\end{itemize}

\State \textbf{Detection and Classification Assessment:} 
\begin{itemize}
    \item Compute instantaneous changes~\eqref{eq:DeltaOmega}. 
    \item Execute decision function $C$~\eqref{eq:inst_C} within the time window and update buffer $C_t$.
    \item Compute the dominant coordination pattern within the time window. 
    \item Assign the current coordination label $C$.
\end{itemize}

\Return $C$.
\end{algorithmic}
\end{small}
\end{algorithm}

As new filtered angular velocity readings are pushed into the buffers and $C_t$ is adjusted, the ILC classification label $C$ varies. 
To this end, the threshold $P$ plays an important role. 
Smaller values can lead to chattering-like behaviors, where classification of the detected HSA kicking pattern
may change abruptly. 
Larger values can make the algorithm very restrictive in terms of detecting Anti-Phase and In-Phase ILC, thus leading to false negatives. 
Together with the threshold $\delta$, they constitute the most crucial hyperparameters of our algorithm. 
The effect of selecting these parameters was tested separately with the first 10 preliminary trials discussed earlier.

In the experiments we conducted, the sampling rate set at the ROS level was $f=60$\;Hz. 
Further, we selected $\epsilon=25$\;deg/s and
$\sigma=17$ based on manual tuning in the set of the first 10 preliminary testing sequences. 
These two filter cutoff parameters are primarily dependent on HSA dynamics and should be tuned first, as they directly impact the signals used for detection and classification. 
To determine the most appropriate threshold parameters, we assessed the accuracy of classification in the first 10 preliminary testing sequences for $\delta=\{0.8,1,1.2\}$\;s and 
$P=\{25,50,75,100\}$\;$\%$. 
The best combination was then chosen and employed over 30 sequences that integrated SA$^{\textbf{2}}$R actions in response to variations in the detected coordination pattern in real time.

\subsubsection{Analytical DSP-based Pattern Classification}
The second method builds on analytical DSP to handle cases in which the time delay caused by using a moving time window may lead to classification errors. 
This method, which has previously been used for gait analysis~\cite{souza2023use}, leverages the physical properties of the analytical signal, utilizing frequency-domain filtering, Hilbert-based phase extraction, and statistical decision boundaries to classify each sample of the recorded signals offline. 
A comparison of the two methods is presented in Table~\ref{tab:comparison_summary}.
\looseness=-1

The method is structured as follows. 
First, the raw inertial data are extracted from the collected rosbag files and processed offline, using the same IMU recordings as in the moving-time window method.
The $Z$-axis gyroscope streams are extracted as the primary input for the Hilbert-based phase estimation. 
The HSA outcome column provides categorical labeling, while the flags from the first algorithm serve as a benchmark for comparative performance analysis. 
A normalization routine aligns telemetry with annotation records by setting the origin ($t=0$) at the first recorded timestamp as 
    $t_{norm} = t_{absolute} - t_{start}$.
To map discrete manual labels to the high-frequency IMU stream, a Nearest-Neighbor Interpolation scheme is used, that is,  
    $L_i = \text{Label}\left( \arg \min_{j} |T_{imu, i} - T_{gt, j}| \right)$.

\begin{table}[!ht]
\centering
\caption{Comparison of key features between the moving-window-based and the analytical DSP-based methods for kicking pattern detection and classification.}
\label{tab:comparison_summary}
\begin{tabularx}{\columnwidth}{@{}l >{\hsize=1.0\hsize}X >{\hsize=1.0\hsize}X@{}} 
\toprule
\textbf{Feature} & \textbf{Moving-window-based} & \textbf{Analytical DSP-based} \\ \midrule
\textbf{Logic} & Sign-count Ratio ($P_i$) & Continuous Relative Phase ($\phi_{rel}$) \\ 
\textbf{Resolution} & Moving Window ($\delta = 1.0$\;s) & Sample-by-Sample (Offline) \\ 
\textbf{Filter} & Gaussian Kernel ($\sigma = 17$) & 4th-order Butterworth ($f_c = 1$\;Hz) \\ 
\textbf{Noise Floor} & Per-leg Magnitude Threshold ($\epsilon$) & Analytic Envelope ($A_L, A_R > 0.25$\;rad/s) \\ 
\textbf{Symmetry} & N/A & Power Dominance Ratio ($R_{amp} < 6$) \\ 
\textbf{Time Delay} & Buffer Dependent & Offline (Zero-phase, Non-causal) \\ \bottomrule
\end{tabularx}
\end{table}

Rather than a moving window and a ratio of sign changes for classification, and to eliminate buffer dependency, we utilize a 4th-order Butterworth filter (normalized cutoff $f_c = 0.02$, i.e. $1$\;Hz after resampling to $100$\;Hz) to replace the initial Gaussian smoothing ($\sigma = 17$). 
The magnitude response of the Butterworth filter is  
    $|H(j\omega)| = \frac{1}{\sqrt{1 + (\omega/\omega_c)^{2n}}}$, 
with $n=4$. 
Applied forward and backward (zero phase), the filter preserves the temporal alignment of kicking pattern initiation, at the expense of being non-causal. 
The filtered signal $s(t)$ is transformed to a complex analytical signal $z(t)$, so the instantaneous amplitude envelope $A(t)$ and phase $\phi(t)$ can be separated. 
This yields $z(t) = s(t) + j\hat{s}(t) = A(t)e^{j\phi(t)}$, 
where $\hat{s}(t)$ is the Hilbert Transform. 
The envelope represents the magnitude of the signal regardless of oscillation phase, 
\begin{equation}
    A(t) = |z(t)| = \sqrt{s(t)^2 + \hat{s}(t)^2}\;.
\end{equation}
The coordination metric is defined by the Continuous Relative Phase (CRP) between the left ($L$) and right ($R$) limbs as 
\begin{equation}
\phi_{rel}(t) = \Big| \big((\phi_L(t) - \phi_R(t) +\pi) \bmod 2\pi \big) - \pi \Big|\;. 
\end{equation}
%
%
\noindent Inter-limb coordination is classified as In-Phase when $\phi_{rel} < 1.0$ rad and Anti-Phase when $\phi_{rel} > 2.1$ rad. 
The region between $1.0$ and $2.1$\;rad (determined empirically) serves as a transitional ``dead zone'' designed to minimize state flickering during motion onset.

To differentiate between ILC patterns (C1--C4) and patterns without ILC (N1--N4), a multi-stage energy and symmetry gate was implemented. 
The Power Dominance Ratio ($R_{amp}$) evaluates the symmetry between limbs to reject asymmetrical artifacts (e.g., motor vibration). 
It is defined as 
\begin{equation}
    R_{amp}(t) = \frac{\max(A_L(t), A_R(t))}{\min(A_L(t), A_R(t)) + \epsilon_0}\;, 
\end{equation}
with $\epsilon_0=10^{-5}$ a constant to prevent division by zero. 
To capture extreme divergences often missed by temporal averaging, we monitor states via a Peak Power Dominance Ratio, $R_{amp}^{peak} = \max_{t} \left( R_{amp}(t) \right)$.

\begin{figure}[htb]
  \centering     \includegraphics[width=\columnwidth,
trim={8pt 12pt 15pt 10pt},
clip]{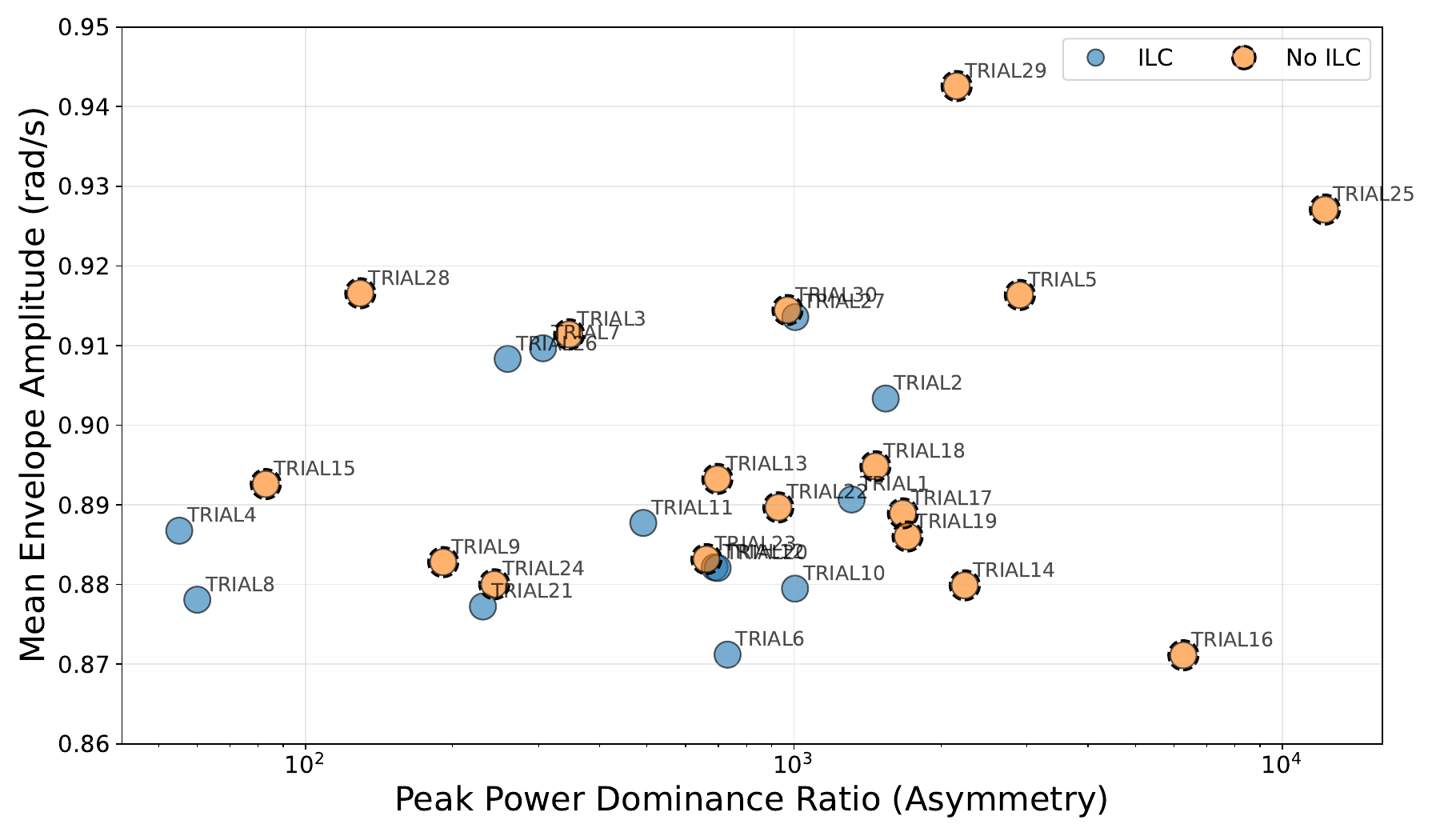}
    \caption{Trial-level power-dominance ratio and envelope amplitude. Each point is one $180$\;s trial (30 total). Color indicates the trial's first labeled pattern (blue: ILC, orange: No ILC). The peak power-dominance ratio exceeds $50$ in every trial, since every trial contains unilateral patterns, and mean envelope amplitude varies little (about $0.87$ to $0.94$\;rad/s), so neither trial-level statistic separates the two groups.}
  \label{fig:dec}
\end{figure}

The vertical clustering of no ILC patterns (N1--N4) at the same amplitude level as ILC patterns (C1--C4) demonstrates that signal intensity alone is an insufficient classifier (Fig.~\ref{fig:dec}). 
Introduction of the $R_{amp}$ gate leads to a horizontal separation of several orders of magnitude, effectively ``slicing" the decision space to isolate periodic, bilateral kicking motions.

\begin{figure}[htb]
\vspace{2pt}
  \centering
  \includegraphics[width=0.9\columnwidth,
trim=39 10 40 43,
clip]{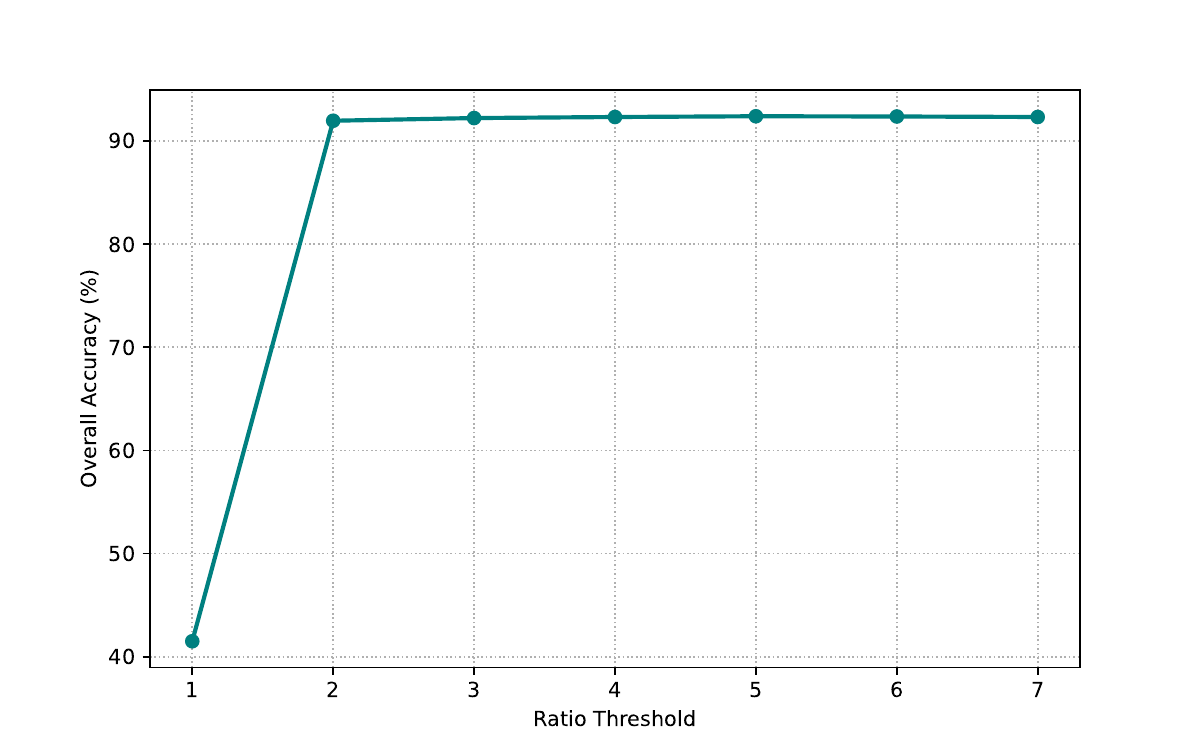}\vspace{-6pt}
\caption{Sensitivity of overall accuracy to the ratio gate $R_{amp}$. A sharp accuracy increase was observed between thresholds 1 and 2, where the system began to effectively distinguish coordinated kicking. Accuracy remained at about $92$\% for all thresholds between 2 and 7; the value of $6$ was chosen.}
  \label{fig:ratiogate}
  \vspace{-2pt}
\end{figure}

The Instantaneous Active State ($\mathcal{S}_{act}$) is triggered when the bilateral system meets both energy and symmetry constraints,  
\begin{equation}
    \mathcal{S}_{act} = (A_L > A_{\text{thresh}}) \land (A_R > A_{\text{thresh}}) \land (R_{amp} < 6)\;,
\end{equation}
where $A_{\text{thresh}} = 0.25$\;rad/s. 
From Fig.~\ref{fig:dec}, No ILC trials (N1--N4) typically exhibit peak ratios exceeding $10^3$ whereas ILC maintains $R_{amp}^{peak} \leq 10^3$. 
Different values for the ratio gate are shown in Fig.~\ref{fig:ratiogate}. 
Accuracy is nearly constant for ratio thresholds between 2 and 7, and $6$ was chosen within this range. 
\looseness=-1

\begin{figure}[htb]
  \centering
  \includegraphics[width=\columnwidth]{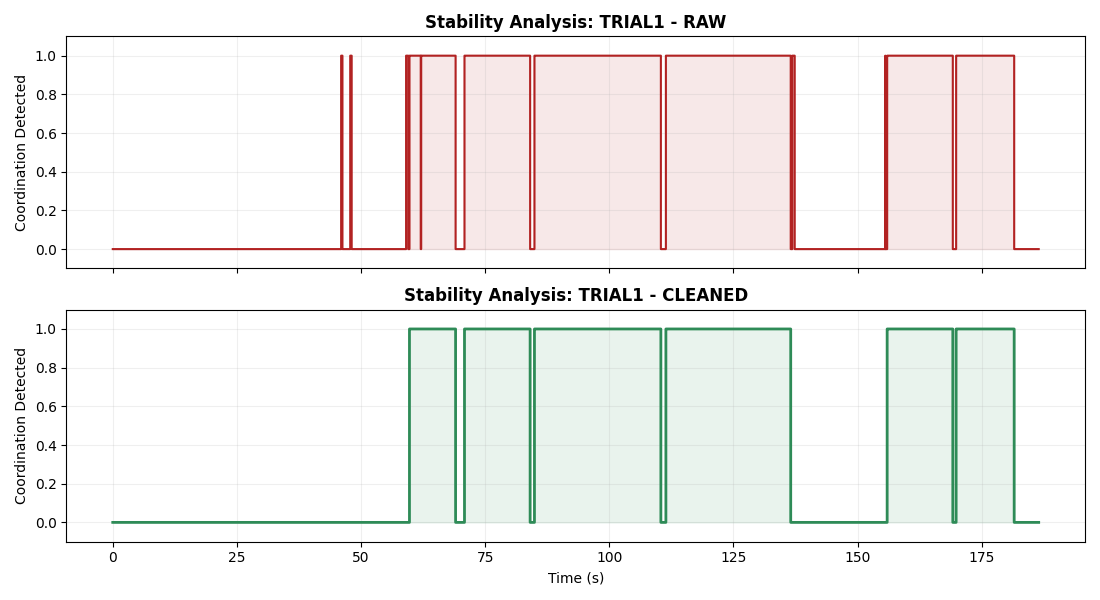}
  \vspace{-21pt}
\caption{Stability analysis of coordination detection in a sample trial (Trial 1). The bottom panel (cleaned) demonstrates the efficacy of the morphological opening and closing filtering pipeline against the top (raw) high-frequency flickering caused by transient phase fluctuations and sensor noise, bridging minor gaps and eliminating isolated noise spikes.}
  \label{fig:morphological}
  \vspace{-0pt}
\end{figure}

Finally, morphological cleaning based on binary set theory is applied to the coordination mask, $M$, to prevent control signal chattering. 
To achieve so, we set 
\begin{equation}
    M_{clean} = (M \bullet S_{fill}) \circ S_{rem}\;,
\end{equation}
where binary closing ($\bullet$) with $S_{fill}$ ($0.45$\;s) bridges dropouts and binary opening ($\circ$) with $S_{rem}$ ($0.70$\;s) removes transient false positives. 
The effect of this filter is shown in Fig.~\ref{fig:morphological}.

\renewcommand{\arraystretch}{1.25}
\begin{table}[!t]
\centering
\caption{LSTM Network Parameters}
\label{tab:lstm_hyperparameters}
\begin{tabular}{@{}>{\raggedright}p{2.00cm} >{\raggedright}p{2.50cm} >{\raggedright\arraybackslash}p{2.95cm}@{}}
\toprule
Category & Parameter & Configuration Value\\
\midrule
Network & Data Channels & 2 ($z$-axis Gyroscope) \\
Topology & LSTM Layers & 2 \\
         & Hidden Dimension & 64 Elements \\
         & Dropout Rate & 0.2 \\
         & Dense Mapping & Linear $\rightarrow$ 3-Class Softmax \\
\midrule
Data & Window Size & 60 Frames ($1.0$\;s) \\
Framing & Target Rate & $60$\;Hz \\
         & Scaling & Window-wise Z-score \\
\midrule
Training & Optimizer & Adam ($lr = 0.001$) \\
Pipeline & Loss Metric & Cross-Entropy Loss \\
         & Batch / Epochs & 128 / 15 Epochs \\
\bottomrule
\end{tabular}
\vspace{-0pt}
\end{table}

\subsubsection{Learning-based (LSTM) Pattern Classification}
In addition to the moving-window and DSP-based classification methods, we implemented a (deep) learning framework designed to learn the latent temporal dynamics of inter-limb coordination. 
We employed a Long Short Term Memory (LSTM) network, which is suited for sequence prediction, with two layers and 64 hidden units. 
The network was configured to process normalized rolling window segments of the z-axis velocity from both the left and right IMU sensors. 
We evaluated whether nonlinear feature extraction can surpass the performance of traditional signal processing in high-fidelity cases, while also testing the model's sensitivity to stochastic perturbations in the input signal. 
A summary of the network's hyperparameters and their assigned values for training is given in Table~\ref{tab:lstm_hyperparameters}; training lasted for 15 epochs, and the model with the lowest validation loss was retained. 
Data partitioning was performed strictly at the trial level (20 trials for training, five for validation, and five for testing), using a fixed random seed (42). 
Continuous kinematics (at $60$\;Hz) were segmented into $1$\;s sliding windows following trial assignment, ensuring that overlapping temporal windows originating from the same trial were retained within the same subset and never divided across splits. 
The network was trained on two different consumer-grade laptops (Apple MacBook M1 8GB and Dell Intel Core i7-11800H 16GB RAM) and took approximately 10 minutes in total on both machines.

\subsection{Variables of Interest and Statistical Analysis}
The primary variables of interest were the kicking pattern classification accuracy, SA$^{\textbf{2}}$R response accuracy, and latency. 
Classification accuracy was assessed by comparing the algorithm's output label at each time point to the actions programmed into the HSA and by assessing the label appropriateness. 
The accuracy of the SA$^{\textbf{2}}$R response was determined by assessing the correctness of the action performed by the SA$^{\textbf{2}}$R at each time point relative to the HSA actions. 
The SA$^{\textbf{2}}$R response latency was computed as the time elapsed between the first change in the label during a kicking pattern and the SA$^{\textbf{2}}$R immediate response that aligns correctly with this change. We conducted Friedman's test (violation of normality was verified using the Shapiro-Wilk test) on the computed latency values to assess differences across the eight levels of HSA kicking patterns (N1, N2, N3, N4, C1, C2, C3, and C4).
The analysis was performed on data from 30 observations for each condition using SPSS 29.0.2.0. 

\subsection{\textcolor{black}{Closed-Loop Adaptive Kicking Pattern Controller}} \label{sec:closed_loop_controller} 
To transition the testbed from a real-time perception pipeline into a two-stage closed-loop contingency learning framework, an adaptive behavioral controller was implemented on the HSA. 
The controller models infant contingency learning as an operant conditioning process, where the HSA dynamically selects its next kicking pattern based on the history of targeted 3D rewards received from the SA$^{\textbf{2}}$R. 
The set of executable kicking patterns (action space) comprises eight discrete patterns, grouped into three structural families whose patterns the controller treats as indistinguishable: In-Phase ILC (C1, C2), Anti-Phase ILC (C3, C4), and No ILC (N1, N2, N3, N4). 

The adaptive behavior is governed by a one-state Softmax Q-learning algorithm. At each episode $k$, after executing kicking pattern $p$, the expected reward value $Q(p)$ is updated according to \begin{equation} 
Q(p) \leftarrow Q(p) + \alpha\,\big(r_k - Q(p)\big)\;, 
\label{eq:q_update} 
\end{equation} 
where $\alpha = 0.8$ represents the learning rate. 
The immediate numerical reward $r_k$ delivered to the HSA is defined by the SA$^{\textbf{2}}$R classification output, 
\looseness=-1
\begin{equation} 
r_k = \begin{cases} +1.0, & \text{if Anti-Phase ILC (C3, C4) detected} \\ 
+0.9, & \text{if In-Phase ILC (C1, C2) detected} \\ 
-0.3, & \text{if No ILC (N1--N4) detected} 
\end{cases}\;. 
\label{eq:reward_rule} 
\end{equation} 

Rewards are assigned from the majority of the SA$^{\textbf{2}}$R  classification outputs over each episode, which makes them robust to transient misclassifications. 
The update~\eqref{eq:q_update} is applied to all patterns in the family of the executed pattern. 
Action selection for the subsequent episode is determined stochastically via a Boltzmann (Softmax) distribution over the updated Q-values 
\begin{equation} P(p) = \frac{\exp\big(Q(p)/\tau_k\big)}{\sum_{j=1}^{8} \exp\big(Q(j)/\tau_k\big)}\;, \label{eq:softmax} 
\end{equation} 
where $\tau_k$ is the dynamic Softmax temperature parameter governing exploration over exploitation. 
In practice, lower values increase greedy selection toward higher Q-values, whereas higher values encourage uniform exploration across pattern families. 
In our work, to balance initial behavioral exploration with progressive policy convergence, $\tau_k$ follows an exponential decay schedule as 
\begin{equation} 
\tau_{k+1} = 0.976 \cdot \tau_k, \quad \tau_1 = 0.5\;, \label{eq:tau_decay} 
\end{equation} 
annealing from $\tau_1 = 0.5$ at trial initialization to $\tau \in [0.29,0.32]$ at the end of each trial. 
At trial initialization, Q-values are set to $0.5$ for ILC patterns (C1--C4) and to $(0.5 - \tau_1 \ln 2)$ for No ILC patterns (N1--N4), yielding an initial selection probability of $P \approx 0.33$ per pattern family.  
The heuristic moving-window algorithm was selected for physical closed-loop deployment due to its causal operation and bounded computational cost during real-time Q-table state updates, whereas the analytical DSP framework remains a candidate for processing unsegmented streaming data once a causal implementation is evaluated. 

The experimental protocol in this stage comprised 10 independent real-time trials. 
Each trial consisted of two consecutive phases. 
The Acquisition Phase lasted for $150$\;s during which the SA$^{\textbf{2}}$R actively delivered targeted 3D rewards upon classifying ILC kicking patterns (16--19 episodes per trial, mean 17.6). 
The Extinction Phase lasted for $30$\;s, during which the SA$^{\textbf{2}}$R hovered continuously, penalizing every pattern with $r_k = -0.3$ to evaluate behavioral extinction and exploration decay (3--4 episodes per trial, mean 3.8). 
Each episode consisted of a fixed $4$\;s active kicking movement (varying between two to three cycles depending on the kicking pattern) followed by a leg pose reset, resulting in an average episode duration of $8.3 \pm 0.9$\;s. 
These discrete episode boundaries and explicit leg pose resets were implemented to mitigate joint overheating and mechanical wear on the NAO HSA. 

From an implementation viewpoint, the NAO HSA runs on Python 2.7 that is deprecated in ROS. 
To bridge the high-level Python 3 ROS-based perception and Q-learning stack running on the primary workstation with the legacy Python 2.7 and NAOqi execution firmware on the HSA, commands were transmitted via a lightweight, low-latency TCP socket server (Port 5005) over a dedicated local network connection.
\looseness=-1

\begin{table*}[!t]
\centering
\caption{Classification Accuracy (in $\%$) when Varying Thresholds $\delta$ (in s) and $P$ (in $\%$) tested over the 10 Preliminary Trials. 
The Combinations $\delta\,@\,P$ with {\1{Top-1}}, {\2{Top-2}}, and {\3{Top-3}} Accuracies  for each Kicking Pattern are Highlighted. (Best Viewed in Color.)}
\label{tab:test}
\resizebox{\linewidth}{!}{
\begin{tabular}{@{}lcccccccccccc@{}}
\toprule
& $0.8\,@\,25$ & $0.8\,@\,50$ & $0.8\,@\,75$ & $0.8\,@\,100$ & $1.0\,@\,25$ & $1.0\,@\,50$ & $1.0\,@\,75$ & $1.0\,@\,100$ & $1.2\,@\,25$ & $1.2\,@\,50$ & $1.2\,@\,75$ & $1.2\,@\,100$ \\
\midrule
N1 & 82.10 & 84.09 & 93.60 & \3{97.73} & 81.65 & 85.38 & 95.08 & \2{98.48} & 81.08 & 86.23 & 95.78 & \1{98.66} \\
N2 & 89.50 & 91.13 & 93.19 & \3{97.26} & 89.07 & 90.92 & 93.39 & \2{98.11} & 88.58 & 90.62 & 93.61 & \1{98.72} \\
N3 & 87.41 & 89.28 & 94.77 & \3{98.94} & 86.83 & 90.44 & 95.27 & \2{99.88} & 86.30 & 90.23 & 95.86 & \1{100.00} \\
N4 & 87.52 & 89.90 & 94.51 & \3{98.85} & 87.27 & 90.06 & 94.45 & \2{99.40} & 86.89 & 89.69 & 94.93 & \1{99.56} \\
C1 & \1{97.21} & 95.52 & 94.06 & 18.67 & \3{96.89} & 94.68 & 93.51 & 14.97 & \2{96.94} & 94.26 & 92.94 & 12.01 \\
C2 & \1{98.33} & 97.66 & 96.95 & 46.44 & \2{98.24} & 97.31 & 96.36 & 36.16 & \3{98.15} & 96.98 & 95.85 & 32.35 \\
C3 & 89.39 & \1{95.62} & 90.79 & 1.84 & 91.54 & \2{95.30} & 91.74 & 0.02 & 88.03 & \3{95.07} & 88.86 & 0.00 \\
C4 & \3{93.84} & \1{94.52} & 93.52 & 18.60 & 93.25 & \2{93.94} & 92.92 & 6.58 & 92.56 & 93.58 & 92.23 & 5.15 \\
\midrule
Mean & 90.66 & 92.21 & \2{93.92} & 59.79 & 90.59 & 92.26 & \1{94.09} & 56.69 & 89.82 & 92.08 & \3{93.76} & 55.80 \\
SD & 5.10 & 4.16 & \2{1.62} & 40.04 & 5.17 & 3.55 & \1{1.38} & 43.35 & 5.36 & 3.27 & \3{2.27} & 44.29 \\
\bottomrule
\end{tabular}
}
\vspace{-0pt}
\end{table*}

\begin{figure*}[!t]
\vspace{0pt}
  \centering
\includegraphics[width=0.32\linewidth]{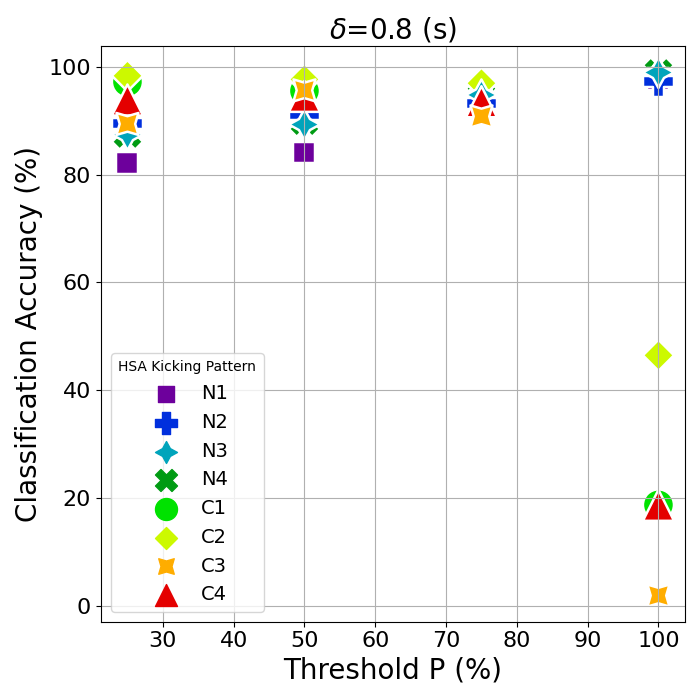}
  \hfill
  \includegraphics[width=0.32\linewidth]{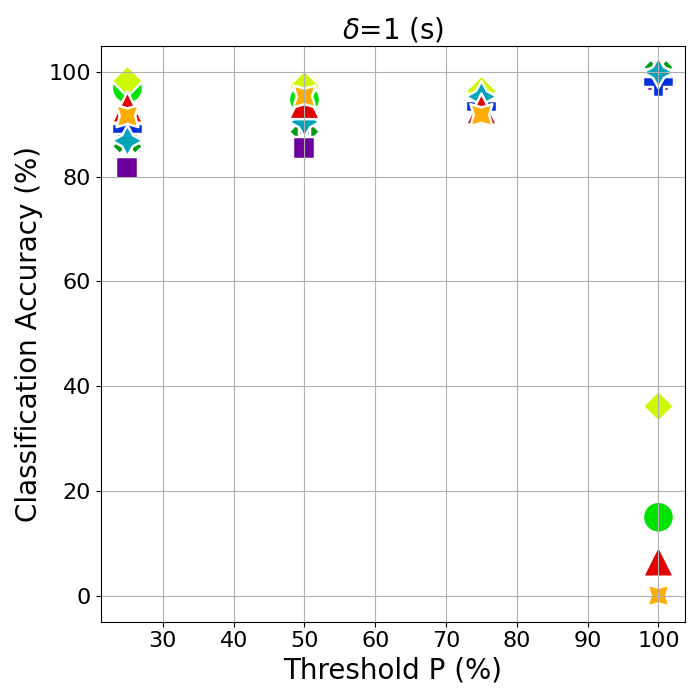}
  \hfill 
  \includegraphics[width=0.32\linewidth]{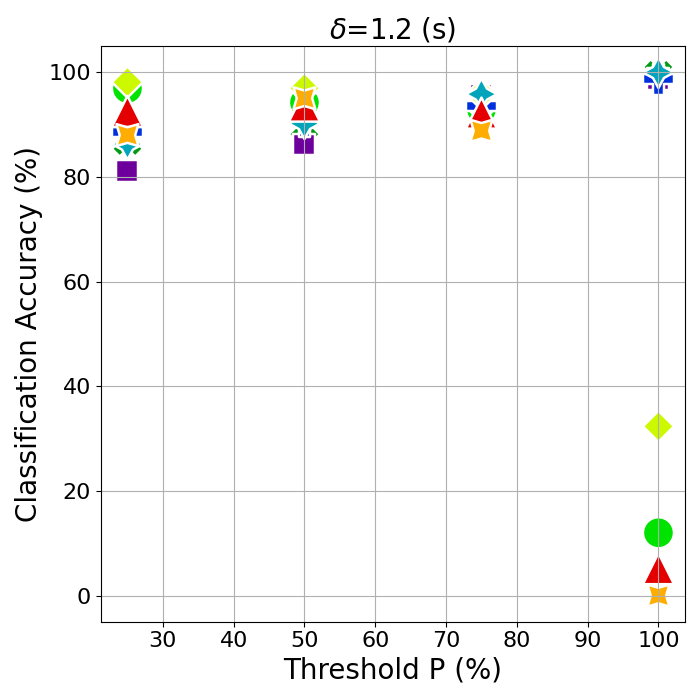}
  \vspace{-6pt}
  \caption{Visual representation of observed classification accuracies for specific kicking patterns in the first 10 preliminary testing sequences. The accuracies are presented for varying values of $P = \{25, 50, 75, 100\}~\%$, with a fixed $\delta = \{0.8, 1, 1.2\}$~\text{s}. (Best viewed in color.)}
  \label{fig:scatter}
  \vspace{-6pt}
\end{figure*}

\section{Results}\label{sec:results}

\subsection{Assessing the Impact of Thresholds $\delta$ and $P$ in Moving-window-based Pattern Classification}
Table~\ref{tab:test} lists the observed accuracies for all tested combinations of varying parameters $\delta$ and $P$. 
Several findings were observed. 
First, selecting $P=100\%$ (i.e. all samples in the window must agree) reduced the mean accuracy for every $\delta$, with a specific bias to provide a No ILC classification. 
While this is correct in the true No ILC patterns N1--N4, the classification accuracy of the In- and Anti-Phase ILC patterns C1--C4 is notably poor. 
This can also be seen in the table's mean and one standard deviation (SD) rows, whereby the mean is low (less than $60\%$ and the standard deviation is comparable to the mean value.  
Selecting $P=25\%$ and $P=50\%$ led to similar accuracies across all cases ($\approx90\%$ when $P=25\%$ and $\approx92\%$ when $P=50\%$ averaged over all values of $\delta$). 
We can see, however, that the spread when $P=50\%$ was smaller compared to when $P=25\%$, with the least variable being the combination of $1.2\,@\,50$. 
Interestingly, the cases with $P=75\%$ were not among those with the highest accuracy for any individual kicking pattern. 
However, they demonstrated two major advantages: their mean values were consistently higher, while their spread was lower, irrespective of the value of $\delta$. 
This suggests that $P=75\%$ can strike a balance between all types of patterns and was selected for follow-on testing. 

The second finding relates to the most appropriate value of $\delta$. 
The results show that the classification accuracy was less affected by the choice of the moving time window. 
The mean accuracy for all values of $P$ are $84.15\%$ for $\delta=0.8$\;s, $83.41\%$ for $\delta=1.0$\;s, and $82.87\%$ for $\delta=1.2$\;s (mean values of standard deviations are consistent, following an inversely proportional pattern). 
Although these differences are small, they may suggest that, in the absence of any other criteria, selecting a smaller time window may be preferred. 
In our case, however, it can be observed that, at the selected $P=75\%$ level, the case of $\delta=1.0$\;s was the one with the highest mean accuracy ($94.09\%$) with the smallest spread ($1.38\%$) and no individual pattern accuracy below $91.74\%$. 
This finding can be visually corroborated in Fig.~\ref{fig:scatter}, whereby the case of $1.0\,@\,75$ has the least amount of spread in the resulting values, the largest minimum value, and the largest mean value. 
Hence, the case of $\delta=1.0$\;s was selected for the follow-on testing.

\begin{figure*}[!t]
  \centering
  \vspace{-6pt}
  \includegraphics[width=\linewidth]{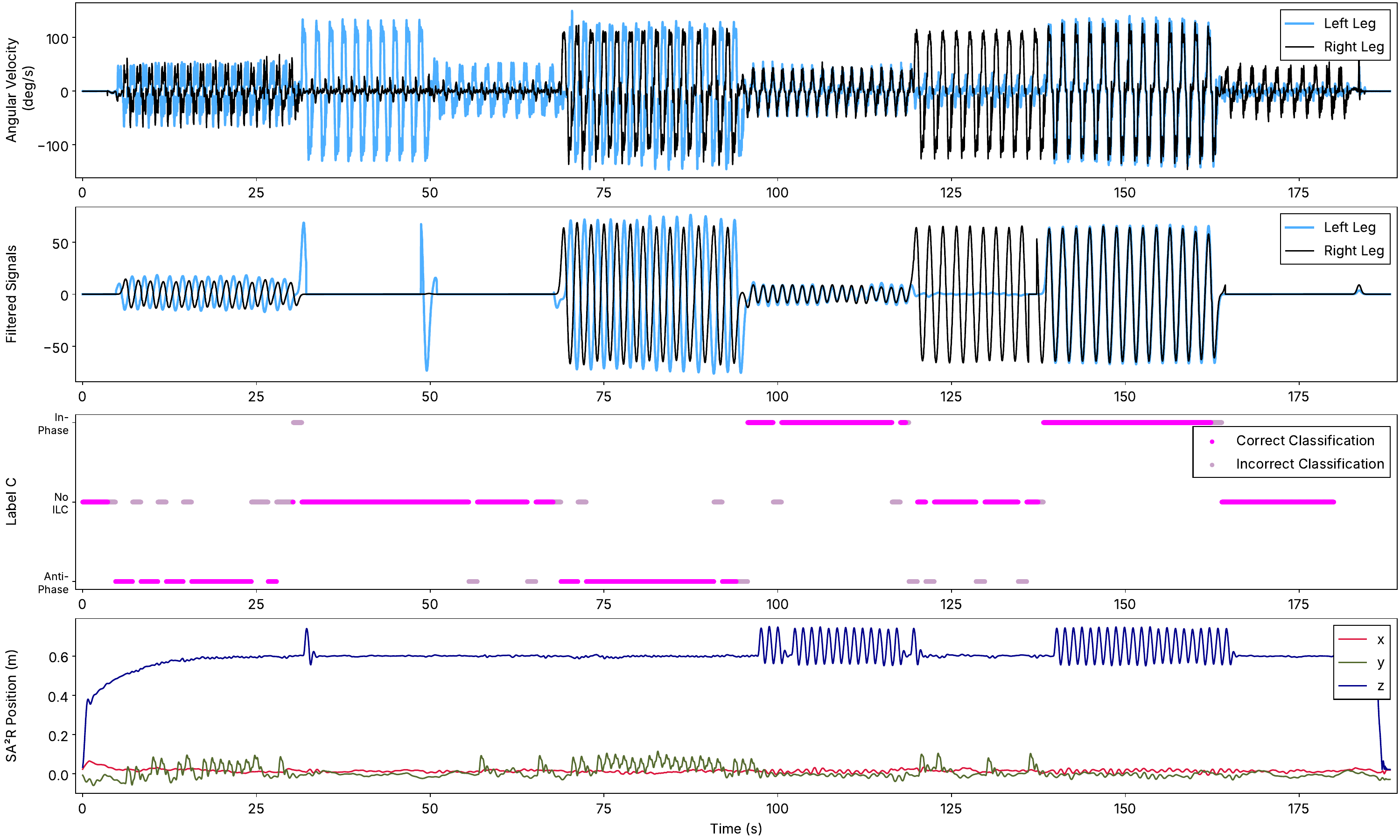}
  \vspace{-18pt}
  \caption{First panel (top to bottom): Raw z-axis angular velocity data from IMU sensors on HSA legs during a three-minute trial.
  Second panel: Signals after applying the threshold $\epsilon$ and Gaussian filtering.
  Third panel: Real-time classification assessment of the algorithm (Label C) at each time point.
  Fourth panel: Three-dimensional position of SA$^{\textbf{2}}$R over time. (Best viewed in color.)}
  \label{fig:trial}
  \vspace{-12pt}
\end{figure*}

\subsection{Assessing SA$^{\textbf{2}}$R Response}

The next phase of the experiments assessed the ability of the SA$^{\textbf{2}}$R to respond to detected changes in coordinated kicking patterns in real time using the moving-window-based pattern classification method.  
In addition, the accuracy of the detection and classification algorithm was reassessed over a larger dataset (30 sequences) employing the selected values of $\delta=1.0$\;s and $P=75\%$, as determined earlier. 
Note that once a SA$^{\textbf{2}}$R action has been issued, no further action can be issued until the current action is completed. 

Figure~\ref{fig:trial} shows qualitative results from one tested sequence ($S_{ex}=\{\text{C3, N1, N2, C4, C1, N3, C2, N4}\}$). 
The top two panels include the raw and filtered angular velocity data. 
The evolution of the output coordination type label, $C$, and the 3D position of the SA$^{\textbf{2}}$R performing actions in response to label $C$ are shown in the third and bottom panels, respectively. 
Table~\ref{tab:qualitative_results} provides the ground truth information for this specific sequence (cf. Table~\ref{tab:kicking_pattern}). 
Some instances can also be viewed in the supplementary video file available at: \url{https://drive.google.com/file/d/1K9EVRCtsdzd4wdsmEX1kNUsVX81kSPbB/view?usp=sharing}.

\renewcommand{\arraystretch}{1.25}
\begin{table}[!t]
\centering
\caption{Ground Truth Information for Tested Sequence $S_{ex}$ in Fig.~\ref{fig:trial}.}
\label{tab:qualitative_results}
\vspace{-4pt}
\begin{tabular}{@{}>{\raggedright}p{1.50cm} >{\raggedright}p{1.70cm} >{\raggedright}p{1.75cm} >{\raggedright\arraybackslash}p{2.50cm}@{}}
\toprule
HSA Pattern & Time Span & True ILC Type & Desired SA$^{\textbf{2}}$R Action\\
\midrule
C3 & $[5-30)$    & Anti-Phase & Move Laterally \\
N1 & $[30-50)$   & No         & Hover \\
N2 & $[50-70)$   & No         & Hover \\
C4 & $[70-95)$   & Anti-Phase & Move Laterally \\
C1 & $[95-120)$  & In-Phase   & Move Vertically \\
N3 & $[120-140)$ & No         & Hover \\
C2 & $[140-165)$ & In-Phase   & Move Vertically \\
N4 & $[165-185]$ & No         & Hover \\
\bottomrule
\end{tabular}
\vspace{-3pt}
\end{table}

Overall, the low-amplitude parts of the signals were attenuated, while the follow-on Gaussian filter helped make the signals more amenable for processing, as desired. 
The occasional failure of the first filter can be associated with the presence of measurement errors. 
There were two types of failure cases: first, response to vanishing errors (see time instants $t=30$\;s and $t=50$\;s) and second, response to persistent errors (see period $t\in[120,140)$\;s).  
Regarding the former, the raw right-leg angular velocity reading was just above the set threshold, then dropped below it, and remained under it for the duration of that pattern. 
Although the signals were correctly attenuated immediately after those two points, there was no attenuation at those specific time instants, and as a result, the left leg angular velocity at those time instants was not filtered (as it should have been). 
These signal spikes cannot be smoothed out instantaneously by the follow-on Gaussian filter.
This issue may, in some cases, result in a false classification and a subsequent single incorrect reward given by the SA$^{\textbf{2}}$R. 
In this specific example, false detection and incorrect reward occurred in the first spike (see SA$^{\textbf{2}}$R motion along the z-axis in the bottom panel of Fig.~\ref{fig:trial}). 
The latter case of persistent errors in $t\in[120,140)$\;s prevented signal attenuation completely and led to treating a significant proportion of that pattern as Anti-Phase ILC, although it was in fact a no-coordination pattern. 
This, in turn, led to providing multiple wrong rewards within that single pattern (see spikes in SA$^{\textbf{2}}$R motion along the y-axis in the bottom panel of Fig.~\ref{fig:trial}). 

\begin{figure}[!t]
\vspace{-6pt}
   \centering
   \adjustbox{trim={0.17cm 1.7cm 0.75cm 1.8cm}, clip}{\includegraphics[width=0.54\textwidth]{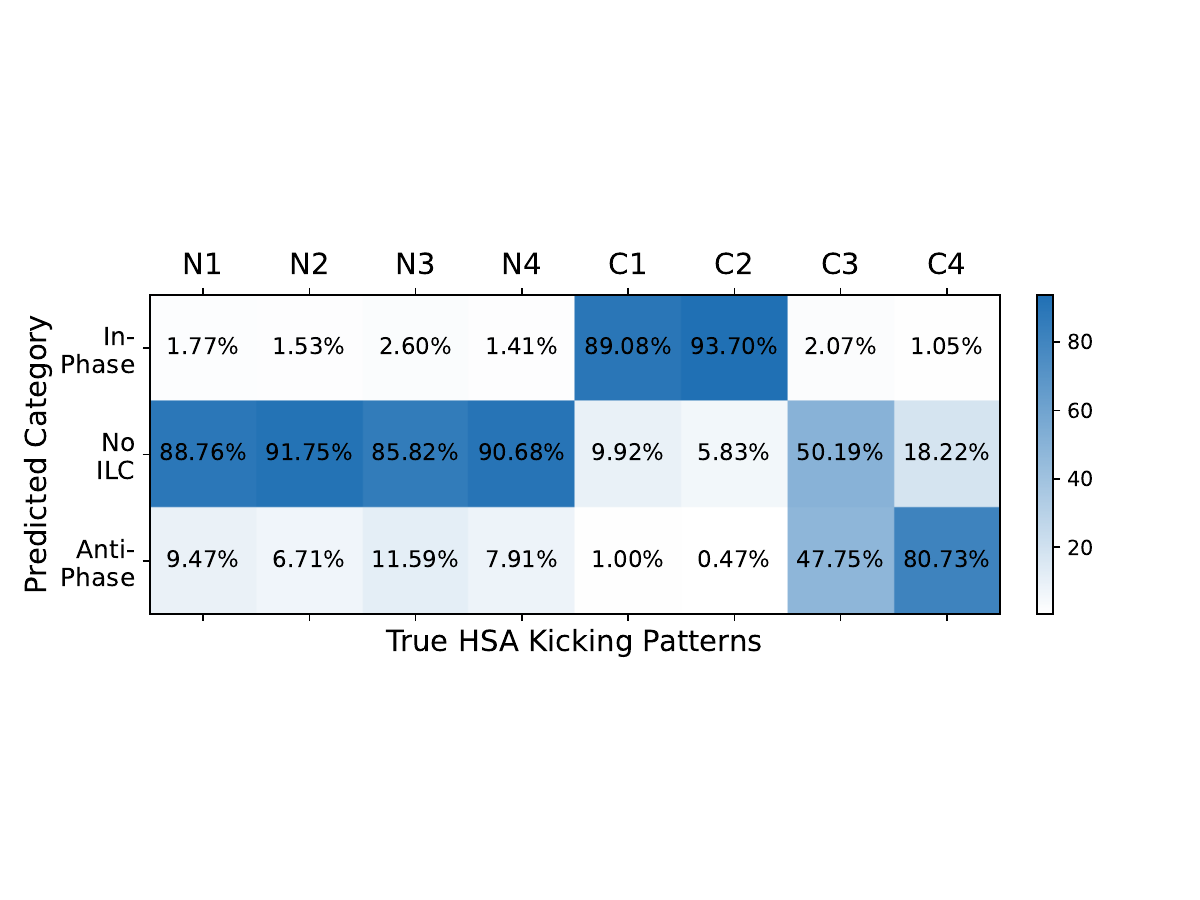}}
   
   \adjustbox{trim={0.17cm 1.7cm 0.76cm 1.8cm}, clip}{\includegraphics[width=0.54\textwidth]{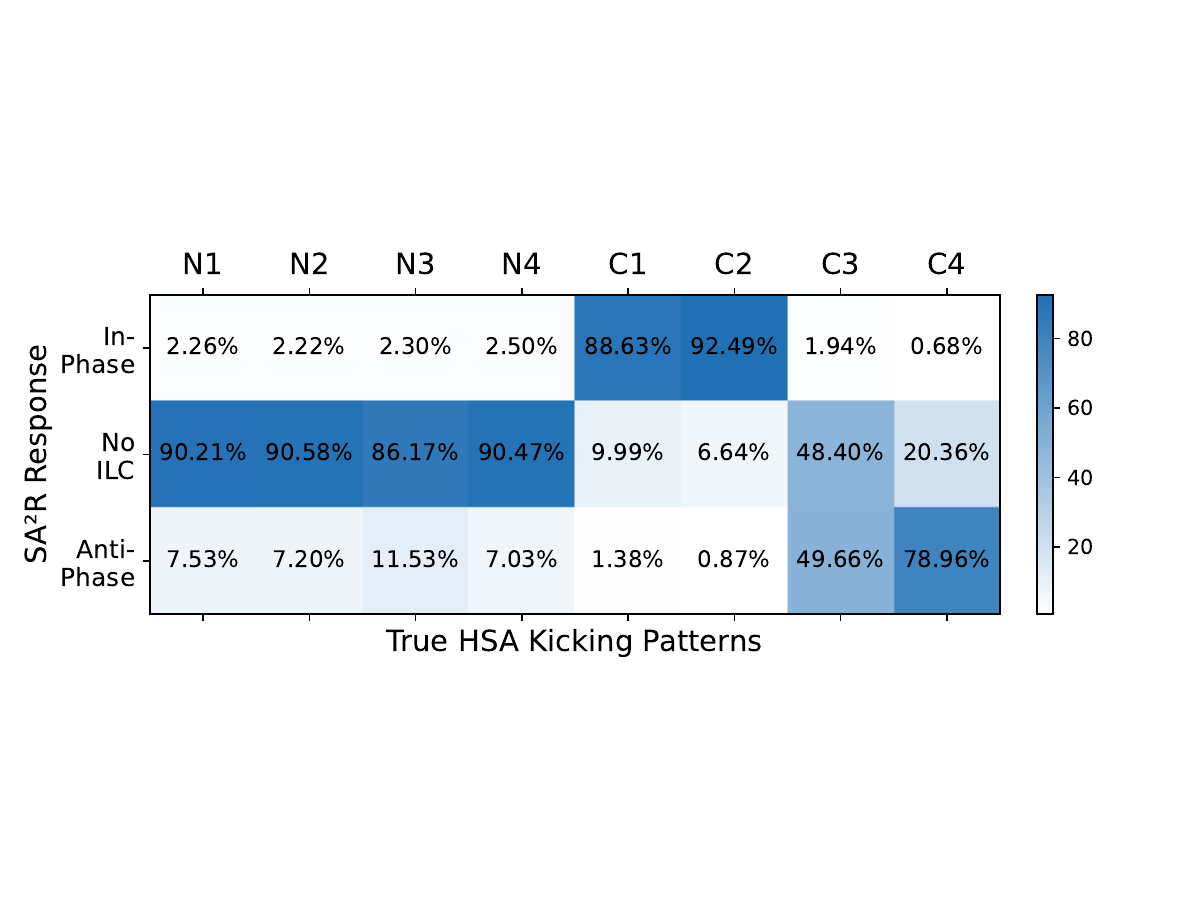}}
   \vspace{-24pt}
   \caption{The top confusion matrix showcases the algorithm's performance in classifying the eight distinct HSA kicking patterns, with true HSA patterns compared against the predicted categories by the algorithm. The bottom confusion matrix displays the SA$^{\textbf{2}}$R response accuracy to the detected kicking patterns, where true HSA patterns are compared against the SA$^{\textbf{2}}$R responses.}
   \label{fig:confusion_flag}
   \vspace{-1pt}
\end{figure}

Quantitative results from all 30 sequences on the kicking pattern classification accuracy and SA$^{\textbf{2}}$R response accuracy are listed in the top and bottom confusion matrices of Fig.~\ref{fig:confusion_flag}, respectively. 
All patterns of no ILC (N1--N4) were classified correctly and with high accuracy (i.e. no label category fell below $85\%$).  
Incorrect classification can be associated with the filters not successfully removing the low-amplitude motion of the non-engaged leg (recall that all No ILC patterns are unilateral kicks or no kicks at all). 
An instance of this is depicted during the interval $[120,140)$\;s in Fig.~\ref{fig:trial} where misclassification (as Anti-Phase ILC) occurred because of the aforementioned persistent errors. 
Similarly, the classification accuracy of the In-Phase ILC patterns (C1 and C2) was high (i.e. over $88\%$ for all cases). 
The misclassification instances in these cases can be associated with the tuning parameters $\delta$ and $P$ in our algorithm; however, overall, the detection of In-Phase ILC was the most accurate. 
In contrast, the detection and classification of Anti-Phase ILC patterns (C3 and C4) yielded mixed results. 
Pattern C4 is comparatively better (i.e. accuracy over $78\%$ in all cases). 
However, the results show that for the C3 pattern, the algorithm got confused and classified correctly less than $50\%$ of the cases. 
An instance of this is illustrated in Fig.~\ref{fig:trial}, during the interval $[5-30)$\;s. 
Although signal filtering worked as desired, the output label $C$ (third panel of Fig.~\ref{fig:trial}) switched between Anti-Phase ILC (correct) and No ILC (incorrect). 
While this can also be associated with tuning parameters $\delta$ and $P$ in our algorithm, it is worth noting that C3 is the most complex kicking pattern 
performed by the HSA; if observed at discrete time instants, it may appear as a single-leg kick. 
(We discuss these in-depth in the next section.)

\begin{figure}[!t]
\centering
\includegraphics[trim={2.7cm, 0cm, 3.45cm, 2cm},clip,width=0.925\columnwidth]{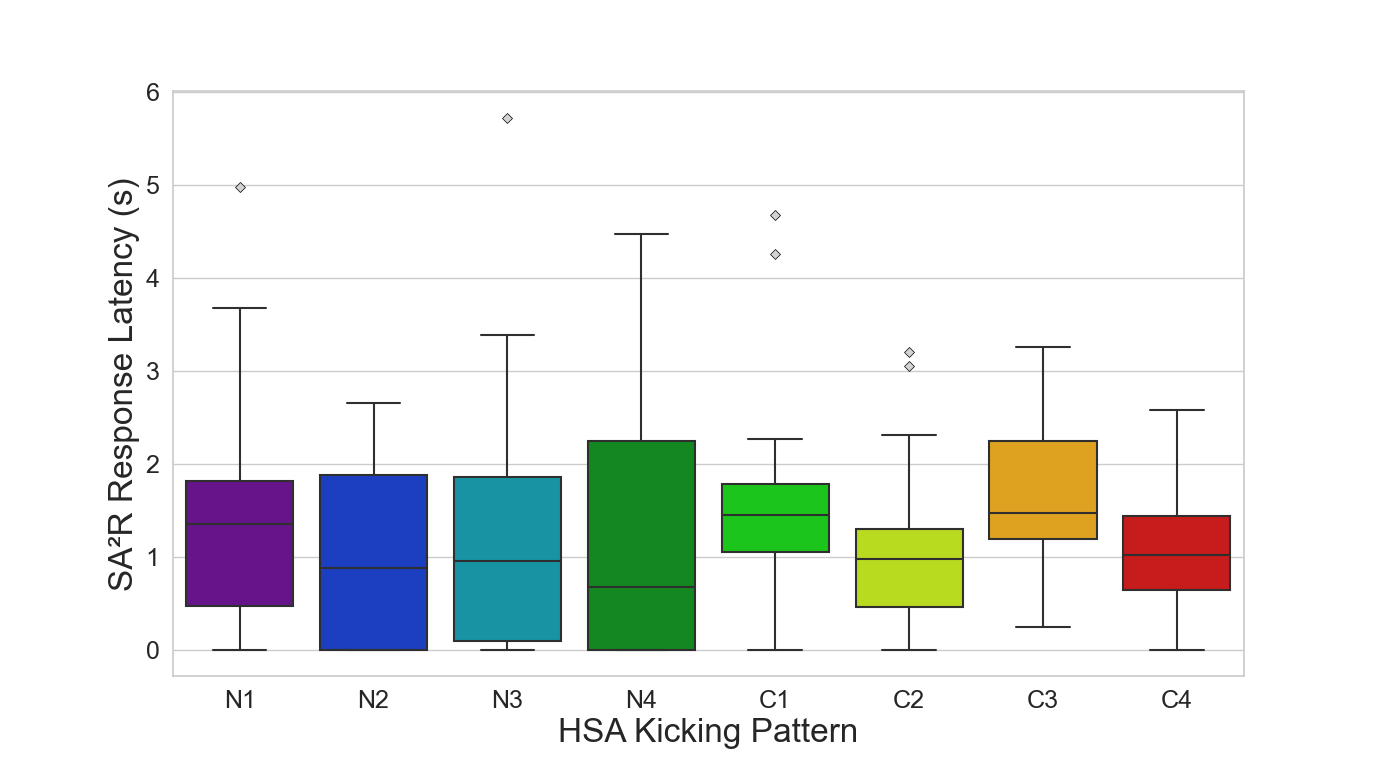} 
  \vspace{-10pt}
  \caption{SA$^{\textbf{2}}$R response latency across HSA different kicking patterns.}
  \label{fig:rt}
  \vspace{-0pt}
\end{figure}

Comparing the reported accuracies between the two panels of Fig.~\ref{fig:confusion_flag}, the findings were consistent, but the specific values varied. 
The differences in the listed values are associated with the design of our system. 
A SA$^{\textbf{2}}$R action cannot be revoked or altered once issued until it is fully completed. 
This introduces uncertainty into the overall system.
An instantaneous misclassification can lead to an incorrect SA$^{\textbf{2}}$R action for part of a specific kicking pattern. 
Depending on the actual kicking sequence, this may lead to either lower accuracy (for instance, at time instant $t=30$\;s in Fig.~\ref{fig:trial}) or improved accuracy (if misclassification occurs close to an instant of switching from one pattern to another).

Figure~\ref{fig:rt} shows the SA$^{\textbf{2}}$R response latency statistics aggregated over the eight kicking patterns. 
No significant differences were found across the different patterns ($\chi^2=11.515$, $p=0.118$). 
However, it can be observed that the spread in terms of coefficient of variation (CV) in no ILC patterns (CV: $\{0.88, 0.94, 1.03, 1.16\}$ for \{N1, N2, N3, N4\}, respectively) was larger than in ILC patterns (CV: $\{0.64, 0.71, 0.48, 0.67\}$ for \{C1, C2, C3, C4\}, respectively).

\begin{table}[!t]
\vspace{0pt}
\centering
\caption{SA$^{\textbf{2}}$R Response Latency when Transitioning Between Patterns.}
\begin{tabular}{lcccc}
\toprule
Case & Transition Type & \# Occurrences & Mean & SD \\
\midrule
1&~~~~~~~~~\hspace{3pt}// $\rightarrow$ \{N*, C*\}        & 30 & 0.49 & 0.70 \\
2&~~~~~\{N*\} $\rightarrow$ \{C1, C2\}     & 34 & 1.61 & 0.97 \\
3&~~~~~\{N*\} $\rightarrow$ \{C3, C4\}     & 36 & 1.45 & 0.63 \\
4&\{C1, C2\} $\rightarrow$ \{N*\}~~~~~     & 30 & 1.93 & 1.12 \\
5&\{C3, C4\} $\rightarrow$ \{N*\}~~~~~     & 30 & 1.46 & 1.04 \\
6&\{N*\} $\rightarrow$ \{N*\}        & 42 & 0.93 & 1.14 \\
7&\{C1, C2\} $\rightarrow$ \{C3, C4\}  & 12 & 1.50 & 1.11 \\
8&\{C3, C4\} $\rightarrow$ \{C1, C2\}  & 18 & 1.05 & 0.48 \\
9&\{C1, C2\} $\rightarrow$ \{C1, C2\}  & 3  & 0.00 & 0.00 \\
10&\{C3, C4\} $\rightarrow$ \{C3, C4\}  & 5  & 1.07 & 1.15 \\
\bottomrule
\end{tabular}
\label{tab:sar_latency_full}
\end{table}

We further assessed the effect of the preceding pattern on response latency. 
In Table~\ref{tab:sar_latency_full}, the first row denotes the first pattern in each sequence, which can be either a no ILC pattern (N* denotes any N pattern) or an ILC pattern (C* denotes any C pattern). 
The other rows denote transitions between groups of patterns. 
The table reports the number of related occurrences, and the mean and one standard deviation of the acquired SA$^{\textbf{2}}$R response latency.  
The longest latency was observed when transitioning from C1 or C2 to any N pattern, and the SA$^{\textbf{2}}$R switched from vertical motion to stop and hover. 

Smaller yet comparable latencies were observed in all transitions that involved a switch between SA$^{\textbf{2}}$R motion in either direction and SA$^{\textbf{2}}$R hovering (cf. rows 2--5 in Table~\ref{tab:sar_latency_full}). 
Cases that involved a switch between SA$^{\textbf{2}}$R lateral and vertical motion differed by direction, with the transition from lateral (as a response to C3 and C4 patterns) to vertical motion (as a response to C1 and C2 patterns) featuring smaller latency (cf. rows 7--8 in Table~\ref{tab:sar_latency_full}). 
Cases that did not involve any switch in the SA$^{\textbf{2}}$R motion (cf. rows 6, 9, and 10 in Table~\ref{tab:sar_latency_full}) should be comparable. 
However, a deviation from our expectations was observed (row 9). 
The number of occurrences of these transitions was very small (=3), and no misclassification occurred in any of these three cases. 
Since no changes occurred in the SA$^{\textbf{2}}$R physical motion, the reported latency was null. 
As expected, the shortest non-zero average latency was observed at initialization (row 1), with an SD of $0.70$\;s.

\begin{figure*}[!t]
\vspace{6pt}
  \centering
  \includegraphics[
      width=\textwidth,
      trim=25 10 10 60,
      clip
  ]{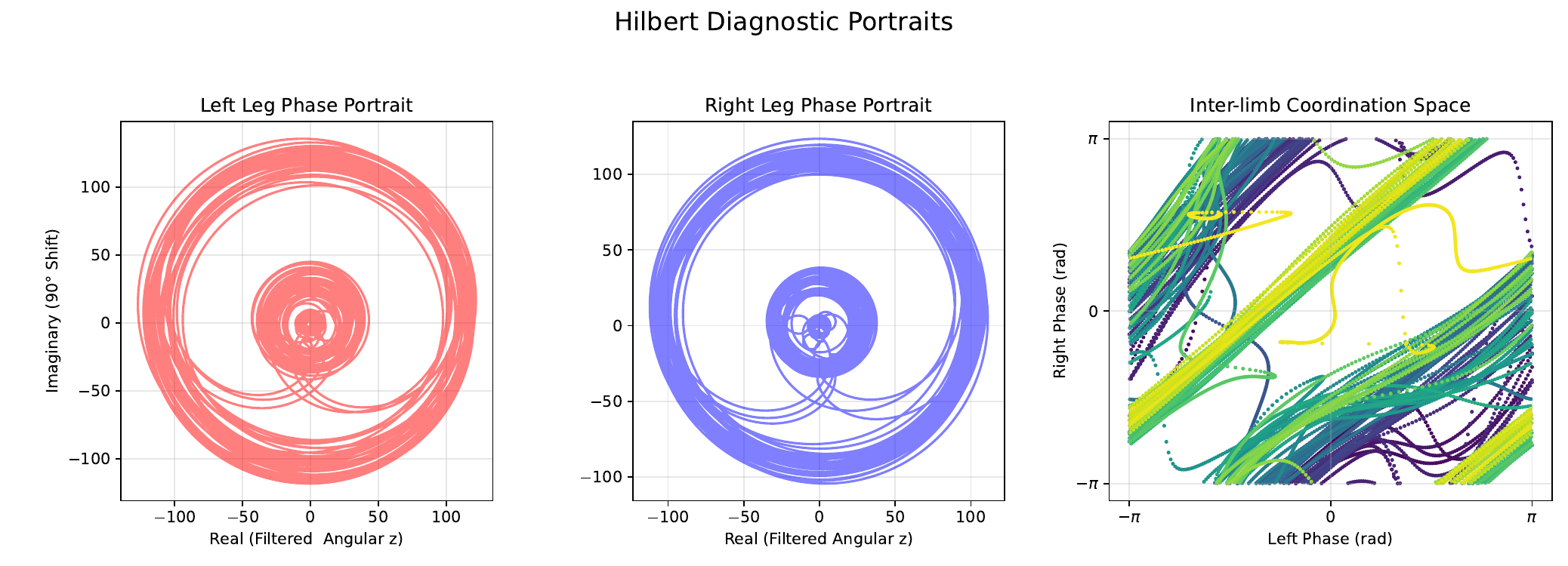}
  \vspace{-8pt}
\caption{The left and center panels display the phase portraits for the left (red) and right (blue) legs, respectively. The emergence of distinct, centered circular trajectories confirms the efficacy of the $1$\;Hz low-pass Butterworth filter. 
The right panel illustrates the ILC space, where dominant diagonal trajectories indicate stable in-phase and anti-phase coordination cycles, while the observable phase-wrapping (discontinuities at the boundaries) characterizes the periodic transitions between kicking patterns.}
  \label{fig:hilb}
  \vspace{-12pt}
\end{figure*}

\begin{figure}[!t]
\vspace{3pt}
  \centering
  \includegraphics[width=\columnwidth,
trim=35 108 80 114,
clip]{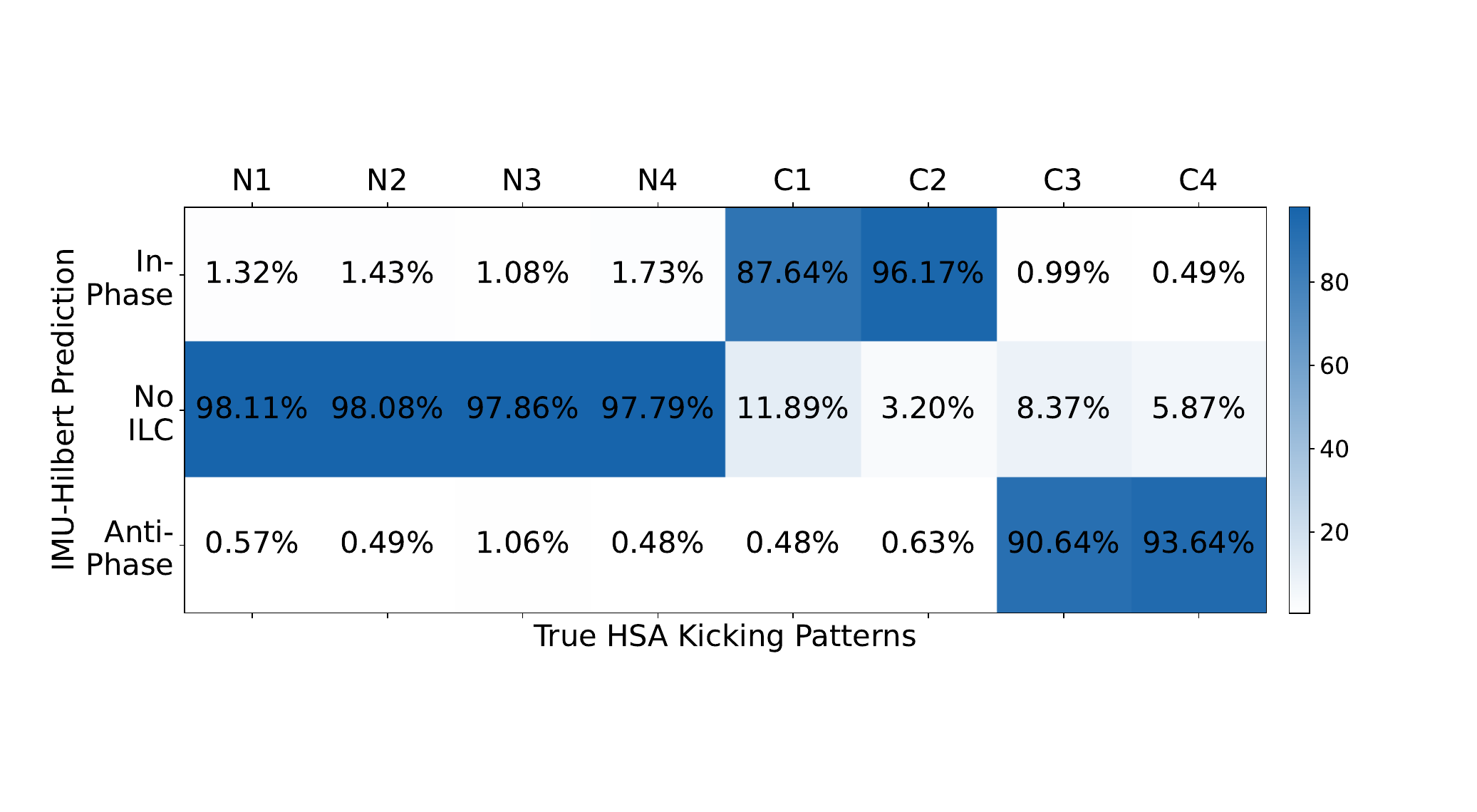}
\vspace{-18pt}
    \caption{Cross-trial classification confusion matrix evaluating the IMU-Hilbert prediction model against annotated ground truth kicking patterns. The model reaches about $98\%$ accuracy on the No ILC patterns (N1--N4) and up to $96.2\%$ on the In-Phase patterns C1 and C2. This is consistent with the $1.0$ and $2.1$\;rad relative phase thresholds.}
\label{fig:newtrial}
\end{figure}

\subsection{Assessing the HSA Response via the Analytical DSP-based Pattern Classification Method}

The transition to the Hilbert-based approach enables instantaneous phase tracking, which improves classification. 
The analytic signal generation is shown in Fig.~\ref{fig:hilb}. 
The depicted phase portraits confirm that the Butterworth filter effectively centers the signal, while the coordination space (right panel) illustrates the dense diagonal clusters that are characteristic of stable and periodic coordinated kicking motions. 
Transition curves between diagonals represent the latency periods. 
The analytical DSP-based method retains high classification accuracy across all No-ILC and the C1 and C2 ILC patterns (as in the moving-window-based method) while also improving accuracy in the C3 and C4 ILC patterns (Fig.~\ref{fig:newtrial}).

Latency was computed on the five held-out test trials as the time from the logged NAO command for a coordinated pattern to the first correct output of each method, using the same rule for all three; a block in which the correct output was already present at the logged command (early) was counted as zero. 
The performance comparison in Table~\ref{tab:performance_comp} demonstrates that the analytical DSP-based pattern classification method leads to increased detection latency compared to the moving-window-based approach (mean $1.39$\;s against $0.44$\;s), with the smallest difference in the parallel hip pattern.
While the moving-window-based method issues a label as soon as the sign-count ratio is met within its buffer, the Hilbert method leverages instantaneous phase rotation to achieve a mean latency of $0.60$\;s for parallel hip kicks. 
The increased latency observed in alternating patterns ($1.37$ and $1.93$\;s) highlights the algorithm's power-dominance gating, which requires a more sustained phase lock to differentiate complex multi-joint movements.
Ultimately, the transition from static, peak-based manual thresholds to an analytic coordination space allows the system to maintain high reliability across variable intensities, effectively filtering out signals that would otherwise trigger false positives in a rule-based framework.

\begin{table}[!t]
\vspace{0pt}
\centering
\caption{Comparison of Detection Results Among the Three Developed Pattern Classification Methods.}
\label{tab:performance_comp}
\footnotesize
\setlength{\tabcolsep}{3pt}
\begin{tabularx}{\columnwidth}{@{}l *{3}{>{\centering\arraybackslash}X}@{}}
\toprule
\textbf{Metric $|$ Method} & \textbf{Moving Window} & \textbf{DSP-based} & \textbf{LSTM-based} \\ \midrule
\textbf{Avg. Latency (s)} & \multicolumn{3}{c}{\textit{Mean [Min, Max]}} \\
\quad Alt. Hip ($n=4$) & $0.34$ $[0.08, 0.76]$ & $1.37$ $[0.65, 1.66]$ & $1.64$ $[0.87, 2.27]$ \\
\quad Alt. Hip-Knee ($n=4$) & $0.36$ $[0.07, 1.08]$ & $1.93$ $[1.70, 2.23]$ & $2.01$ $[1.72, 2.25]$ \\
\quad Par. Hip ($n=5$) & $0.25$ $[0.00, 0.53]$ & $0.60$ $[0.00, 0.94]$ & $1.01$ $[0.33, 1.57]$ \\
\quad Par. Hip-Knee ($n=4$) & $0.87$ $[0.67, 1.23]$ & $1.86$ $[1.08, 3.39]$ & $1.45$ $[1.10, 2.18]$ \\
\quad All patterns ($n=17$) & $0.44$ & $1.39$ & $1.50$ \\ 
\bottomrule
\end{tabularx}
\end{table}

\subsection{Assessing the HSA Response via the Learning-based LSTM Classification Method}

\begin{figure}[!t]
  \centering
  \includegraphics[width=0.99\columnwidth, trim={3.2pt 1pt 0pt 0pt}, clip]{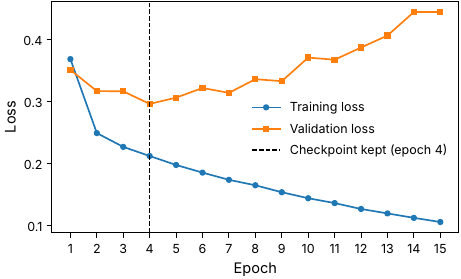}
  \vspace{-16pt}
  \caption{Average Cross-Entropy training and validation Loss over 15 training epochs for the LSTM; the dashed line marks the retained epoch 4.}
  \label{fig:lstm_loss}
  \vspace{-3pt}
\end{figure}

\begin{figure}[!t]
  \centering
  \includegraphics[width=\columnwidth, trim={8pt 1pt 0pt 0pt}, clip]{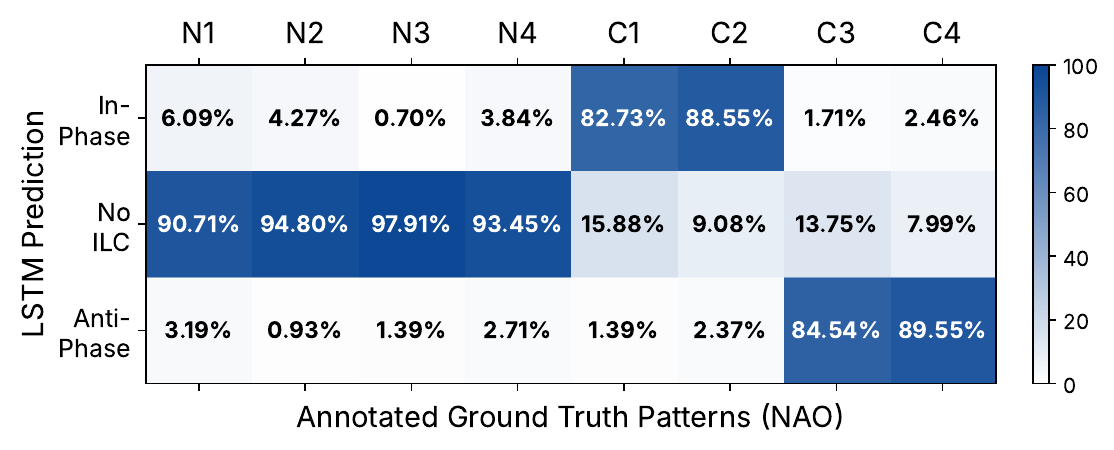}
  \vspace{-21pt}
  \caption{Baseline confusion matrix illustrating the classification accuracy of the LSTM model under non-noisy conditions across all HSA kicking patterns.}
  \label{fig:lstm_cm_clean}
  \vspace{0pt}
\end{figure}

The average cross-entropy training and validation loss over 15 epochs is illustrated in Fig.~\ref{fig:lstm_loss}.
The validation loss was lowest at epoch 4 and increased thereafter, so the model from that epoch was retained. 
The resulting learned model was evaluated using the five held-out test trials (Fig.~\ref{fig:lstm_cm_clean}).
The model correctly identified non-coordinated motions (N1--N4) with an average accuracy of $94.2\%$.
For active coordinated cycles, the LSTM isolates In-Phase patterns (C1--C2) at an average accuracy of $85.6\%$ and Anti-Phase configurations (C3--C4) at $87.0\%$, for a mean of $90.3\%$ across the eight patterns.
This performance surpasses the heuristic moving-window-based method ($83.3\%$ on the same five trials) but remains below the analytical DSP-based framework ($94.3\%$), whose thresholds were, however, tuned on all 30 trials, including these five. 
Furthermore, as summarized in Table~\ref{tab:performance_comp}, the LSTM has the highest mean latency of the three methods.

\begin{figure*}[!t]
  \centering
  \includegraphics[width=\textwidth]{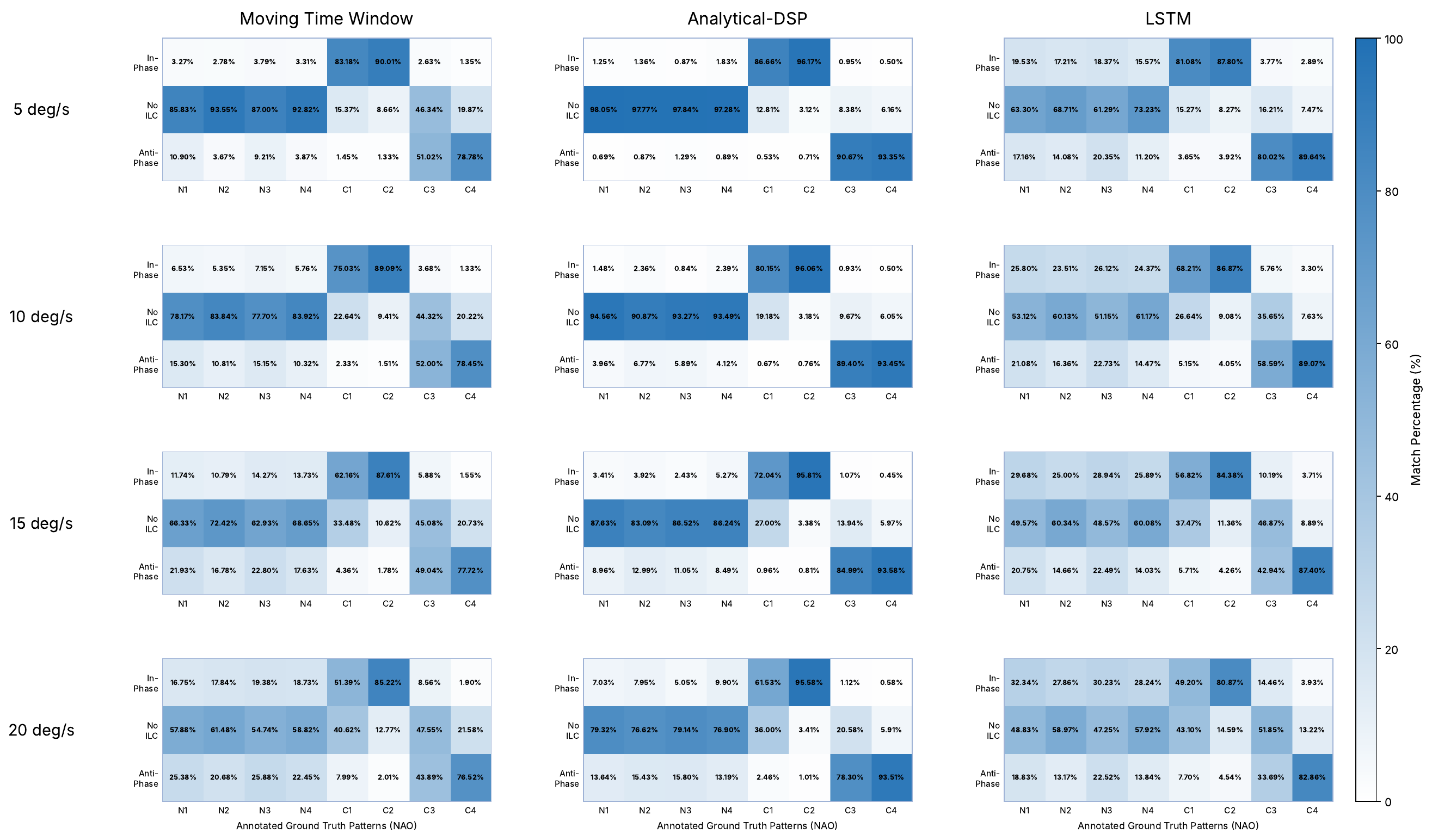}
  \vspace{-18pt}
  \caption{Comparative stress-test evaluation grid showing the degradation of classification matrices for the Moving Time Window (left column), Analytical DSP/Hilbert (center column), and LSTM (right column) techniques under expanding band-limited Gaussian noise ($0.4-1$\;Hz) for amplitudes ($5-20$\;deg/s).}
  \label{fig:noise_robustness_grid}
  \vspace{-9pt}
\end{figure*}

\subsection{Evaluating Robustness to Noisy Data}
The noise stress-test results (Fig.~\ref{fig:noise_robustness_grid}) reveal differences in robustness to noisy data across the three frameworks. 
At a low noise level ($5$\;deg/s), all methods preserve the fidelity for coordinated motions, although the LSTM begins to demonstrate degradation in the No ILC patterns. 
As noise amplitudes escalate to moderate levels ($10-15$\;deg/s), the static constraints of the moving window produce considerable false-positive triggers, while the LSTM performs worse overall, aside from the C2 and C4 categories, mistaking high-energy band-limited frequencies for active coordination.
At the maximum added noise ($20$\;deg/s), the LSTM collapses, scattering predictions across the state space and only having greater than $80\%$ accuracy for cases C2 and C4, and an overall average accuracy of approximately $57\%$ on its five held-out test trials. 
Conversely, the analytical DSP pipeline maintains operational viability, limiting false-positive triggers in the N-series baselines and an overall accuracy of approximately $80.1\%$, whereas the moving window approach has an average accuracy of $61.2\%$. 
Consequently, the analytical DSP framework is the most robust of the three to noisy data in this offline evaluation.

\subsection{Closed-Loop Contingency Learning and Pattern Selection Adaptation}
\label{sec:results_closed_loop}
In the framework described so far, the HSA kicking patterns were prerecorded and the SA$^{\textbf{2}}$R responded to them. 
This naturally leads to the question of whether the HSA can learn from these rewards and adapt by increasing the selection probability of ILC kicking patterns. 
The HSA learning and selecting the next kicking pattern based on the SA$^{\textbf{2}}$R reward tests the limits of real-time perception, as a misclassification by the moving-window algorithm can lead to suboptimal HSA learning. 
\looseness=-1

\begin{figure}[!t]
\centering
\includegraphics[width=0.975\columnwidth]{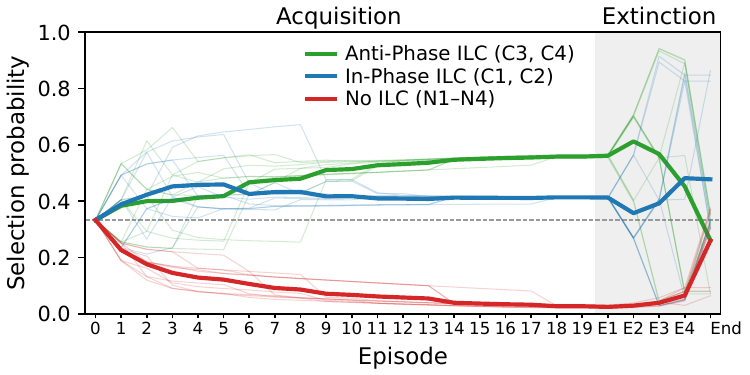}
\vspace{-9pt}
\caption{Pattern family selection probabilities across the ten real-time closed-loop trials for In-Phase ILC (C1, C2), Anti-Phase ILC (C3, C4), and No ILC (N1--N4). Semi-transparent lines depict individual trial trajectories, while solid lines represent the mean across all trials. During the acquisition phase, the SA$^{\textbf{2}}$R delivered targeted 3D rewards for ILC kicking patterns, with Episode 0 representing the equalized initial selection probabilities ($P \approx 0.33$). 
During the extinction phase (episodes $E1\text{--}E4$, shaded region), the SA$^{\textbf{2}}$R hovered continuously while withholding positive rewards. The ``End'' state denotes the selection probabilities at the conclusion of the extinction phase.} 
\label{fig:closedloop}
\end{figure}

To verify the feasibility of a closed-loop perception-response cycle under these constraints, the real-time experimental protocol described in Section~\ref{sec:closed_loop_controller} was executed using the heuristic moving-window classification method, selected for its causal operation and the lowest detection latency among the three methods (Table~\ref{tab:performance_comp}). 
Aggregating the results over the 10 trials (Fig.~\ref{fig:closedloop}), by the end of the acquisition phase, the selection probability of No ILC kicking decreased to $P = 0.027 \pm 0.004$. 
Concurrently, the selection probabilities for the two ILC families rose to $P = 0.559 \pm 0.003$ (Anti-Phase ILC) and $P = 0.414 \pm 0.001$ (In-Phase ILC). 

In the extinction phase, the SA$^{\textbf{2}}$R hovered continuously without delivering positive rewards ($r_k = -0.3$). 
As a result, the algorithm started exploring again, reassigning the selection probabilities among the patterns in an attempt to earn positive rewards. 
During this phase, the No ILC family probability climbed to $P = 0.260 \pm 0.128$, while Anti-Phase ILC decreased to $P = 0.262 \pm 0.130$. 
The In-Phase family displayed no consistent single trend, with its probability rising when another family was penalized and falling when selected, finishing extinction at $P = 0.478 \pm 0.254$. 

\section{Discussion}
\label{sec:discussion}

This paper describes the development and evaluation of a two-stage closed-loop contingency learning framework using a Socially Assistive Aerial Robot (SA$^{\textbf{2}}$R) and a Humanoid Synthetic Agent (HSA) for future use in infant contingency learning paradigms. 
Rather than relying on static open-loop sequences, this work demonstrates a complete closed-loop interaction, where real-time perception of inter-limb coordination directly drives an adaptive behavioral controller on the synthetic agent via targeted 3D rewards. 
Using a small humanoid robot in lieu of a human participant provides a highly controlled and repeatable environment to rigorously validate both the real-time perception and reinforcement learning algorithms before translational deployment with vulnerable infant populations~\cite{craig2008developing,mavor2007human}. 

A multi-tiered algorithmic approach was devised to classify different coordination patterns in the kicking motion and was evaluated alongside an adaptive Q-learning controller on the HSA, with distinct targeted 3D rewards delivered by the SA$^{\textbf{2}}$R. 
The classification pipeline achieved strong performance and robustness to noise, with the analytical DSP framework rectifying moving-window confusion points to achieve over $90\%$ accuracy across seven of eight patterns. 
When deployed in the physical real-time loop, the heuristic moving-window method enabled prompt reward delivery with a mean SA$^{\textbf{2}}$R response latency of $1.27$\;s. 
Crucially, when closing the loop, this real-time reinforcement drove rapid motor adaptation in the HSA, shifting selection probabilities from uniform exploration ($P \approx 0.33$) to over $97\%$ coordinated kicking patterns. 
We discuss these findings, their developmental implications, and the strengths and limitations of our methodology next.

\subsection{Closed-Loop Contingency Learning and Adaptation} \label{sec:discussion_closed_loop} 
The closed-loop experimental results demonstrate that pairing the SA$^{\textbf{2}}$R real-time perception pipeline with an adaptive behavioral controller creates a functional two-stage contingency learning loop. 
By transitioning from preprogrammed kicking sequences to real-time pattern selection, the HSA successfully modified its motor output in response to the spatial reinforcement provided by the aerial robot. 

The rapid shift in selection probabilities during the acquisition phase, where the probability of uncoordinated kicking (N1--N4) dropped from $P \approx 0.33$ to $P = 0.027 \pm 0.004$, while coordinated ILC patterns (C1--C4) rose to over 97\% combined, validates that targeted 3D rewards can effectively guide motor selection. 
This operant conditioning dynamic closely models infant contingency learning paradigms~\cite{rovee1978topographical, jacquey2020detection}, where infants modulate lower-limb coordination when provided with contingent visual or spatial feedback~\cite{sargent2014infant, fitter2019socially}. 
Furthermore, utilizing a one-state Softmax Q-learning framework reflects the established computational and neural mechanisms governing human action-outcome acquisition under stochastic exploration~\cite{morris2022neural}. 

A critical insight from these trials is the interaction between classification latency and reinforcement stability. 
Because the heuristic moving-window classifier operates causally with low computational overhead, the lowest mean detection latency of the three methods ($0.44$\;s, Table~\ref{tab:performance_comp}), and a mean SA$^{\textbf{2}}$R response latency of $1.27$\;s (Table~\ref{tab:sar_latency_full}), reward feedback was delivered almost immediately following pattern completion. 
Furthermore, the Softmax Q-learning formulation tolerated the transient misclassifications observed here; occasional misclassifications that resulted in unexpected penalties ($r_k = -0.3$) did not destabilize overall probability convergence across the 10 trials. 

The extinction phase results for the baseline policy ($\alpha = 0.8$) confirm the dynamic and reversible nature of the learned behavior. 
When positive reinforcement was withheld, the HSA did not remain locked in coordinated kicking states, but instead resumed behavioral exploration across its action space, as reflected by the increase in the No ILC selection probability (from $P=0.027 \pm 0.004$ to $P = 0.260 \pm 0.128$). 
This reversible adaptation verifies that the learned preference was actively driven by contingent robotic feedback rather than a permanent state convergence or algorithmic artifact. 

To evaluate the parametric sensitivity of this adaptation, lower learning rates ($\alpha = 0.5$ and $\alpha = 0.4$) were evaluated without altering any other experimental parameters. 
For $\alpha = 0.5$, despite smaller Q-value update steps, the selection probabilities reached values by the end of the acquisition phase similar to the baseline $\alpha = 0.8$ policy (Anti-Phase ILC: $0.56$, In-Phase ILC: $0.40$, and No ILC: $0.04$). 
For $\alpha = 0.4$, the HSA still successfully acquired the contingency during acquisition, with ILC probabilities steadily rising from initialization while the No ILC case gradually declined ($0.05$); however, the In-Phase ILC ($0.35$) case remained near its initial level without surpassing Anti-Phase ILC ($0.60$) for most of acquisition. 
Under extinction conditions, these lower learning rates exhibited slower probability shifts, with No ILC increasing by less than $0.10$ (rising from $0.04$ to $0.11$ for $\alpha = 0.5$, and $0.05$ to $0.08$ for $\alpha = 0.4$, compared to the increase from $0.027$ to $0.260$ for $\alpha = 0.8$). 
\looseness=-1

Since all runs shared the same temperature schedule, the slower extinction at lower learning rates reflects the smaller Q-value updates. 
The annealing of $\tau_k$ toward $[0.29, 0.32]$ may further contribute to this inertia by committing the Softmax selection toward previously reinforced actions after positive rewards cease; however, its effect was not isolated in our experiments. 
Future algorithmic refinements could therefore elevate $\tau_k$ when the running average reward drops (e.g., resetting $\tau_k \leftarrow \tau_1$ when it falls below zero), and evaluate whether this re-enables exploration during extinction without compromising acquisition stability. 
Crucially, studies (albeit for adults) have shown that human learners exhibit considerably lower learning rates ($\alpha \in [0.2,0.3]$)~\cite{lefebvre2017behavioural}. 
Thus, parameterizing $\alpha$ and $\tau$ on the HSA provides a principled mechanism to simulate diverse human learner profiles, establishing multi-session training protocols prior to clinical deployment.

\subsection{Kicking Pattern Classification}
The first step in implementing our learning contingency loop involved classifying specific patterns of the kicking motion.
These kicking patterns lay the foundation for the rewards; thus, they were selected based on what is being observed in infants during the development of this action~\cite{thelen1983shifting,cohen1971synchronous, thelen1991infant}.
This is a challenging task considering the complex dynamics of infant motion.
The accuracy of classification methods tends to decrease when dealing with transitions between complex motor tasks, such as different coordination patterns~\cite{preatoni2020supervised, haggard1991task}. 
Prior work has used different types of sensors to classify motor actions.
In infants, images were used to classify spontaneous kicking or body movements in the supine position to identify the movement characteristics of individuals at risk for neurological disorders, with an accuracy of $92\%$~\cite{das2018vision, wu2021rgb, orlandi2018detection}.

For gross motor skills, prior work classified infant actions such as sitting, crawling, standing, and walking, with an average classification accuracy of $81.3\%$ across all actions~\cite{pacheco2021detection}.
In addition to the use of computer vision, other efforts have focused on the use of IMUs to classify motor patterns.
For example, IMU data from the thighs and ankles were used to classify infant body positions (supine, prone, sitting, standing, and held by a caregiver), with an average accuracy of $85–92\%$ across all body positions, depending on the method used~\cite{franchak2023long}. 
More relevant to our task, IMU sensor data were used to classify unilateral and bilateral kicking motions to assess neurodevelopmental risk~\cite{fry2019discriminative}.
Our approach extends this work by focusing on the real-time classification of bilateral kicking patterns to close the loop in our paradigm.

Given the aforementioned challenges and the goal of our paradigm, our developed algorithms were first assessed in real time using an HSA. 
Kicking pattern detection and classification were first conducted using a fixed-size moving-window algorithm. 
The algorithm performed well (seven out of eight patterns were classified correctly and with over $80\%$ accuracy), and and had the lowest detection latency of the three methods, although it varied across patterns (Table~\ref{tab:performance_comp}). 
Its parameters can be tuned directly to adapt to different signal characteristics (e.g., kicking frequency) or adjust the latency at the cost of accuracy in some cases. 

The main drawback of the fixed-size moving window algorithm is that it can become confused in the complex hip-knee anti-phase coordination (C3). 
The underlying challenge is that the algorithm may encounter a transition between two distinct kicking patterns while processing a particular moving time window length during interaction. 
In these cases, the pattern is not clearly defined, causing uncertainty and confusion in the algorithm, thereby lowering its classification accuracy. 
However, it is important to note that despite the low classification accuracy, the reward delivered was rarely inappropriate. 
Specifically, in the vast majority of the cases ($98.06$\%), either no reward (No ILC) or the correct reward (Anti-Phase) was provided; in only $1.94$\% of the cases, the reward given was the one intended for the opposite coordination pattern (In-Phase). 
Importantly, in $49.66$\% of the cases, the correct reward was given, and it was evenly distributed throughout the duration of the C3 pattern, as shown in Fig.~\ref{fig:trial} at the time frame of $5-30$\;s. 
These results suggest that the moving-window-based algorithm can perform robustly for determining the appropriate follow-on reward to be provided by the SA$^{\textbf{2}}$R, even in the case of misclassification. 
One way to address the low classification accuracy in more complex coordinated kicking patterns is to implement a dynamic selection of the percentage of the time window length being assessed. 
Similarly, a dynamically changing threshold value may improve the robustness of measurement errors or small bouts of motion in one leg induced by motion in the other leg.

To address the inherent limitations of the constant window length and threshold value, we devised another classification algorithm based on analytical DSP theory and tools. 
The algorithm can differentiate the true anti-phase coordination at the sample level in offline analysis, effectively resolving the confusion observed in the moving time window algorithm. 
The main limitation of the DSP-based method, as implemented here, is that it operates offline. 
The zero-phase filtering, Hilbert transform and morphological cleaning procedures use the whole trial, precluding a causal, sample-by-sample decision process required to close the loop in real time. 
A causal implementation would introduce additional filter delay, which was not evaluated. 
Certain hyperparameters were also determined empirically (such as the ``dead zone'' region), and these may need to be adapted for different signal characteristics. 

We further assessed how a learning-based method compares in kicking pattern classification. 
Among learning-based methods, an LSTM model was selected given the availability of small data only and the paradigm’s low-latency requirements, although its detection latency was the highest among the three methods (Table~\ref{tab:performance_comp}). 
The LSTM outperformed the moving-window method but not the analytical DSP-based method on the five held-out test trials. 
However, the LSTM's performance degraded rapidly as synthetic noise was infused into the evaluation data, in contrast to the analytic DSP-based method which retained most of its accuracy ($80.1\%$) at the highest noise amplitude. 
Considering that the overall motion of the HSA (and eventually the future human participants) may become less deterministic and more dynamic in practice, real-time model parameter adaptation may be required. 
Such an adaptation may be hard to achieve with an LSTM model, although some recent works in distinctive contexts may be paving a potential way (e.g.,~\cite{bayram2023lstm}). 
In contrast, both the moving-window-based and the analytic DSP-based methods afford a dynamic adaptation of the key parameters that affect kicking pattern classification performance. 
As such, analytical methods may constitute the preferred approach in this paradigm's context.

This research also demonstrated that angular velocity about the axis perpendicular to the sagittal plane (herein the z-axis, as shown in Fig.~\ref{fig:nao_joints})  directly measured from two IMU sensors (one per leg) is sufficient for a well-structured and controlled experimental setup where the motion of the HSA and/or human subject is deterministic. 
Additional degrees of freedom (DoF) motion (e.g., hip abduction and adduction) may be addressed by the inclusion of more IMU sensors to capture the relative segment motion, similarly to our current methods. 
A hypothesis to be tested in future work is that deducing the relative torso-hip angle first, and then applying the provided algorithms, can enable generalization of the current experimental testbed in that respect. 

Furthermore, dynamic adaptation of the various algorithm hyperparameters while using IMU data alone may not always be sufficient, especially as more complex kicking patterns with a higher frequency may emerge in more experienced infants. 
To this end, the fusion of data from sensors that can provide scene understanding information (e.g., a camera) may help determine in which cases hyperparameters (such as the threshold value in the moving-window algorithm) should be increased to better filter measurement errors and induced motion. 
While the experiments with simulated noise infused in the data provide evidence toward the robustness of our methods in that respect, more research is needed to fully test various cases of increased variability. 
Lastly, the initial hyperparameter values may need to differ across experiments involving future human participants. 
To address this, integrating a baseline period would be beneficial, during which an automatic assessment of the thresholds for each participant can be conducted right before starting the main trial, thereby helping to reduce such errors. 
Cases where significant runtime variability exists could be tackled by developing a method that starts with the identified threshold values and adjusts them as new data become available. 
This real-time optimization problem can be addressed by runtime learning afforded, for example, by Koopman operator theory-based methods~\cite{shi2026koopman}.

\subsection{Reward Design and Implementation}
The second part of our contingency paradigm concerns the reward.
In this work, an aerial robot was selected to provide the reward; thus, the SA$^{\textbf{2}}$R was designed to function as a social agent within the environment to communicate with future human (infant) users.
It has been shown that aerial robots can convey non-verbal cues, as humans often engage with them in a social manner, behaving similarly to how they would with pets or other humans~\cite{cauchard2015drone}. 
The speed, altitude, orientation, and reactivity of aerial robots can be perceived as distinct personalities and are associated with emotional states~\cite{cauchard2016emotion}. 

Aerial robots have been used in motor training, for instance, in personalized dance movement therapy to aid individuals with autism spectrum disorder in practicing motor skills~\cite{ascensao2022autonomous}.
In pediatric populations, interactions with aerial robots have been mostly studied in educational robotics settings.
For example, engaging children in assembling, coding, and piloting aerial robots has been shown to significantly enhance their spatial skills~\cite{chou2018smart}. 
Upon piloting aerial robots, children have reported experiencing a sense of achievement~\cite{saiki2021effective}.
Integrating SA$^{\textbf{2}}$R into motor training environments for infants presents a novel approach with the potential to advance the field.

Owing to its causal, online classification, the moving-window-based algorithm was implemented and coupled with the SA$^{\textbf{2}}$R. 
The total reward latency depends on the latencies in classification (reported in Table~\ref{tab:performance_comp}) and the SA$^{\textbf{2}}$R control responsiveness. 
Larger latency was observed when the SA$^{\textbf{2}}$R was required to immediately stop its motion and hover in place, with an average latency of $1.70$\;s (cf. rows 4 and 5 in Table~\ref{tab:sar_latency_full}). 
This additional time may be associated with the time required for the controller to stabilize the SA$^{\textbf{2}}$R. 
In general, the SA$^{\textbf{2}}$R physical motion can be affected by multiple factors, including the dynamics of motion along different directions, altitude and attitude controller tuning, hardware wear and tear, and unmodeled dynamics (e.g., currents in the ambient environment). 
Coupled with algorithm misclassification, these effects can collectively cause a larger latency. 
Prior work on latency in child robot interaction paradigms has shown that a delayed response to an action \((\geq 1.5\;\text{s})\) could negatively affect the children’s perception of the intended message~\cite{alhaddad2020influence}. 

It is also worth noting the use of aerial robots to provide rewards in contingency learning paradigms, in contrast to other means, such as wheeled robots. 
Given that the focus is on the supine position, the aerial robot can operate and deliver reward actions at the infant's eye level or within their immediate field of view. 
Further, unlike ground robots, an aerial robot can move freely in three dimensions, which enables movements that mimic the three-dimensional ``flow" of a kick, providing a high degree of kinematic congruence between the infant's action and the reward. 
In addition, natural motion fluency in hovering can evoke a sense of biomimetic animacy that avoids perceptual mismatch and abrupt mechanistic motions often seen in ground robots. 
As this work is the first step of the paradigm, our long-term goal is to use an infant-friendly aerial robot (e.g., themed as a bee or bird) that leverages the infant's innate sensitivity to biological motion~\cite{simion2008predisposition} to provide a more developmentally appropriate way to elicit attention and learning~\cite{wojciechowska2019designing}.

Lastly, at this stage of development, we relied on the use of a motion capture camera system to get accurate localization data for the aerial robot. 
While this helps ensure precision, it may be too costly for future deployment in out-of-lab settings. 
This can be addressed by deploying onboard localization algorithms (as in~\cite{mohta2018fast}, for example) or using ultra-wideband positioning systems, which are more portable and less costly than motion capture camera systems.  
Future work aims to assess the accuracy of portable localization systems (as well as onboard localization means) in comparison to the gold standard, that is, the motion capture camera systems.

\section{Conclusion}
\label{sec:conclusion}

We presented a two-stage closed-loop contingency learning framework using a Socially Assistive Aerial Robot (SA$^{\textbf{2}}$R) and a Humanoid Synthetic Agent (HSA) to investigate infant-like motor adaptation. 
We developed and evaluated a real-time system capable of identifying and reinforcing in-phase and anti-phase inter-limb coordination using telemetry from two IMU sensors paired with an adaptive Softmax Q-learning controller.  
To assess the feasibility of the system, we utilized the HSA to mimic infant kicking patterns, establishing a highly controlled and repeatable environment to rigorously evaluate both hardware responsiveness and reinforcement learning dynamics prior to clinical deployment with vulnerable infant populations. 

Experimental findings validated both the perception architecture and the closed-loop adaptation. 
The heuristic moving-window classification pipeline enabled low-latency reward delivery while the analytical DSP framework resolved complex pattern ambiguities to maintain high accuracy under synthetic noise. 
Crucially, across 10 physical real-time trials, targeted 3D rewards delivered by the SA$^{\textbf{2}}$R successfully drove motor adaptation in the HSA, shifting kicking pattern selection probabilities from equalized exploration ($P \approx 0.33$) to over 97\% coordinated ILC patterns (Anti-Phase ILC: $0.559 \pm 0.003$, In-Phase ILC: $0.414 \pm 0.001$). 
Penalizing all patterns during the extinction phase led to a prompt resumption of behavioral exploration (No ILC: $0.260 \pm 0.128$), verifying that motor adaptation was dynamically maintained by contingent robotic reinforcement. 

The current work serves as the necessary technical and ethical proof-of-concept, providing a controlled environment to evaluate the technical feasibility and repeatability of the real-time contingency loop before deployment with a vulnerable population. 
Future work will focus on evaluating this environment with infant participants to assess long-term training effects, transitioning the perception pipeline from structured episode boundaries to continuous unsegmented motor output, deploying with marker-less positioning systems, and further advancing the coordination models to adapt to the high variability of spontaneous infant motion.

\bibliographystyle{IEEEtran}
\bibliography{Kouvoutsakis}
\end{document}